%% file: main.tex
\pdfoutput=1
\documentclass{article}
\usepackage{iclr2027_conference,times}
\usepackage[T1]{fontenc}
\usepackage{amsmath,amssymb,amsthm,mathtools}
\usepackage{graphicx,booktabs,multirow,array}
\usepackage{placeins,needspace}
\usepackage{xcolor,microtype,xurl}
\usepackage{fontawesome5}
\usepackage{hyperref}
\definecolor{linkpink}{HTML}{B54D7A}
\hypersetup{colorlinks=true,citecolor=linkpink,linkcolor=black,urlcolor=linkpink,
  pdftitle={Joint Discrete Diffusion},
  pdfauthor={Andreas Bjerregaard and Ole Winther}}
\newcommand{\KL}{\mathrm{KL}}
\newcommand{\E}{\mathbb{E}}

\newcommand{\1}{\mathbf{1}}
\newcommand{\ind}[1]{\1\{#1\}}   

\newtheorem{theorem}{Theorem}[section]

\theoremstyle{definition}

\theoremstyle{remark}

\title{Joint Discrete Diffusion}
\input{author-affiliations}
\input{preprint-style}
\iclrpreprintcopy
\begin{document}
\maketitle
\thispagestyle{jddfirst}
\begingroup
\setlength{\textfloatsep}{10pt plus 2pt minus 2pt}
\setlength{\floatsep}{8pt plus 2pt minus 2pt}
\setlength{\intextsep}{8pt plus 2pt minus 2pt}
\begin{abstract}
Discrete diffusion language models can generate many tokens in parallel, but typically sample each token independently within a step. Quality breaks down drastically at low step counts, motivating tractable models of the joint token distribution. We introduce \textsl{joint discrete diffusion} (JoDD), which adds a small linear-chain conditional random field (CRF) head to a frozen diffusion backbone to model the joint distribution over missing tokens with exact full-vocabulary normalization, marginalization, and sampling. Two ideas make this work in practice: a low-rank contextual parameterization of the pairwise transitions that adds little overhead, and a reveal-all objective that scores all missing tokens at once. Standard small-reveal ELBO training rarely reveals neighboring tokens together and therefore weakly supervises token dependence; reveal-all training removes this bottleneck and lets a single head work on any denoising budget. Across four frozen backbones (\mbox{iLLaDA}, Dream, MDLM, and Duo), a single \raisebox{0.08ex}{\footnotesize$\sim$}100k-parameter head outperforms native decoding in half the steps (\(1.9\times\) throughput) and matched token entropy. From human text-arena evaluations on iLLaDA, reviewers strongly prefer JoDD over both a \(1.7\times\) slower finetuned model and other joint approaches. Finally, a single cross-domain shared head extends these gains to math and code, matching finetuned accuracy roughly \(1.2\times\) faster --- tasks where sampling multiple tokens per step is inherently difficult.
\end{abstract}
\vspace{-11pt}
{\centering
  \renewcommand{\ttdefault}{zi4}
  {\small\raisebox{-0.1ex}{\faGithub}\hspace{0.4em}Code:}
  \href{https://github.com/yhsure/joint-discrete-diffusion}
    {\nolinkurl{github.com/yhsure/joint-discrete-diffusion}}\par}
\vspace{10pt}

\begingroup
\setlength{\intextsep}{4pt}
\begin{figure}[!h]
  \centering
  \includegraphics[width=.90\linewidth,trim=0 6bp 0 15bp,clip]{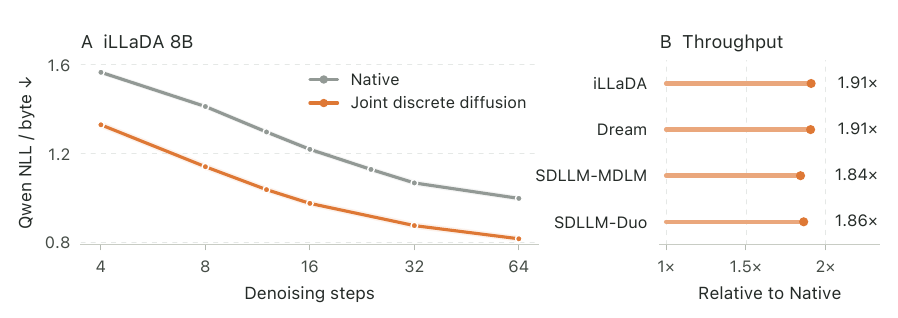}
  \vspace{-6pt}
  \caption{\textbf{Fewer denoising steps with better generation scores.}
  Qwen2.5-7B negative log-likelihood (NLL) on 256-token continuations from
  1,024 held-out prompts (32-token prefixes).
  \textbf{A:} Native (frozen backbone) versus joint discrete diffusion on
  iLLaDA.
  \textbf{B:} Measured throughput relative to Native with twice as many steps
  (16 vs.\ 32 for iLLaDA, Dream, MDLM; 64 vs.\ 128 for Duo; batch size 8).
  See Figure~\ref{fig:frontiers} and Table~\ref{tab:frontier-summary}A for
  full curves and scores.}
  \label{fig:teaser}
  \jddEndCaption
\end{figure}
\endgroup
\vspace{10pt}
\input{body}
\FloatBarrier
\label{main-text-end}

\section*{Acknowledgments}
This work grew out of a mountain retreat hosted by the Center for Basic Machine Learning Research in Life Science (MLLS). We thank Mikkel Rasmussen, Moust Holmes, and Javier S\'aez-Maldonado for their early contributions; Anders N\o rskov, Frederikke Isa Marin, and Anders Krogh for helpful discussions; and the participants of our human preference study. This research was supported by the Pioneer Centre for AI (DNRF grant number P1) and the Novo Nordisk Foundation through MLLS (NNF20OC0062606), the Quantum for Life Center (NNF20OC0059939, A.B.), and CAZAI (NNF22OC0077058, O.W.). We acknowledge the EuroHPC Joint Undertaking for awarding us access to the LUMI supercomputer, hosted by CSC (Finland) and the LUMI consortium, through a EuroHPC Development Access call, and for awarding project EHPC-DEV-2026D11-376 access to JUPITER Booster at the J\"ulich Supercomputing Centre (JSC), Germany.

\section*{Ethics statement}
Our method improves the efficiency of diffusion language models and shares their broader risks, including harmful or biased outputs. Our human study collected blinded preferences between text continuations from anonymous participants.

\clearpage
\endgroup

\bibliography{references}
\bibliographystyle{iclr2027_conference}
\clearpage
\appendix
\input{appendix}
\end{document}

%% file: body.tex
\section{Introduction}
Diffusion language models generate text by repeatedly predicting clean tokens from a masked or corrupted sequence \citep{mdlm2024,dream2025}. Each model evaluation can update many positions, making it possible to generate text with fewer evaluations than there are tokens. Standard decoders are trained to predict \emph{the marginal token distribution} at each position. Sampling the marginals can produce incompatible choices even when the individual token marginals are strong. For example, ``the cat meows'' and ``the dog barks'' are both plausible completions, but independently sampling the last tokens could also lead to the wrongful ``the cat barks.'' Sampling with a lower rate of revealed tokens trades speed for accuracy.

We model the joint distribution of the missing tokens directly by attaching a small contextual conditional random field (CRF) \citep{crf2001} to a frozen diffusion backbone. The backbone supplies token predictions and global context, while the CRF couples neighboring tokens through low-rank pair factors built from shared vocabulary features and a context-dependent gate. The head adds only 72k--135k parameters yet allows exact normalization, marginalization, and joint sampling over the full vocabulary.

Training a joint head with the standard masked-diffusion ELBO barely supervises token dependence. Each training step scores only the random subset of missing tokens revealed in a single reverse step, evaluating a subset marginal rather than the full joint. When each masked token is revealed with probability $r$, individual tokens are scored at rate $r$, whereas a pair of tokens is scored together only at rate $r^2$. At small reveal rates, a model with strong marginals pays almost no penalty for missing their correlation.

We therefore train with a \emph{reveal-all} objective, scoring the complete conditional distribution of all missing clean tokens at once. Every pair is supervised on every update, and the full-joint KL divergence bounds all subset marginals (Appendix~\ref{app:chain-proof}); we formalize this and our other core theoretical results in Lean 4. Because the objective makes no reference to a step schedule, one trained head works across decoding budgets while the decoder chooses how many tokens to reveal per step.

\begin{figure}[!htbp]
  \centering
  \includegraphics[width=\linewidth]{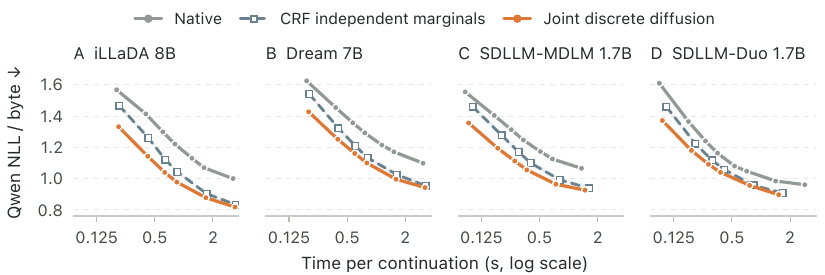}
  \caption{\textbf{Joint discrete diffusion improves the quality--runtime frontier.}
  We train one CRF head per backbone and use it for every budget.
  Curves compare joint draws (orange), independent draws from the same head's
  exact marginals (blue), and Native (gray), with decoding schedules fixed.
  Runtime measures throughput at batch size eight.
  All panels evaluate 256-token continuations from 1,024 held-out prompts
  (32-token prefixes). Error bars are 95\% bootstrap intervals.}
  \label{fig:frontiers}
\end{figure}

On iLLaDA, reveal-all training outperforms finite-step ELBO training in both generation quality and validation ELBO, and sampling jointly beats independent draws from the same CRF's exact marginals. Across iLLaDA, Dream, SDLLM-MDLM, and SDLLM-Duo, one head per frozen backbone improves the quality--runtime tradeoff across budgets under fixed decoding schedules (Figure~\ref{fig:frontiers}), beating the native models under both text evaluators in half the steps for $1.8$--$1.9\times$ higher throughput (Figure~\ref{fig:teaser}).

\paragraph{Related works.}
\citet{chiu2021low} and \citet{yang2022dynamic} propose efficient structured hidden Markov models for large size vocabularies. \citet{sun2019fast} augment non-autoregressive transformer-based models with a CRF head. \citet{floquet2026approximate}, like our method, introduce a CRF head for discrete diffusion, but use mean field instead of exact inference and consider only small vocabulary sized problems. 
The Discrete Copula Diffusion sampler uses an auxiliary auto-regressive model whose computation can dominate runtime at small denoising budgets \citep{copula2025}. Coupled Discrete Diffusion (CoDD) combines a probabilistic circuit with a window-based decoding scheduler \citep{codd2026}. 
Tensor-train diffusion (TTD) couples different positions with tensor-train along the sequence. 
Notably, CoDD, TTD, and our approach may all be viewed as different tensor-train parameterizations, described in detail in our unified view (Appendix~\ref{app:unified}). We show that our approach, JoDD, outperforms CoDD and TTD. To our knowledge, this is the first work to demonstrate substantial practical gains from joint discrete diffusion.

\newpage
\section{Joint discrete diffusion}
\label{sec:method}
We first review discrete diffusion \citep{hoogeboom2021argmax,austin2021structured,mdlm2024,shi2024simplified}, then introduce the joint CRF head, its parameterization, and training objective. Our derivation follows a different route than \citet{mdlm2024} and \citet{shi2024simplified} while still ending up with an equivalent result for the usual case of independent tokens (see Appendix~\ref{app:finite-grid}). We work with text $x$ of length $L$ over a vocabulary $\mathcal V$, so $x\in\mathcal V^L$, and with partially revealed latent states $z\in(\mathcal V\cup\{\mathrm{mask}\})^L$. We write $U(z)$ for \emph{the set of masked positions} of $z$.

\subsection{Generation as a sequence of reveals}
Let $z_0$ be a fully or partially masked initial state. At step $k$, the model draws a set of positions $R_k\subseteq U(z_{k-1})$ from a reveal distribution $\nu(\cdot\mid z_{k-1})$, samples their clean values from $p_{\theta}(x^{R_k}\mid z_{k-1})$, and fills them in to form $z_k$. After $K$ steps every initially masked position is filled. Marginalizing over the reveal order gives the sequence likelihood, and Jensen's inequality turns it into a lower bound:
\begin{equation}
p_\theta(x)=\E_{\nu}\Bigl[\prod_{k=1}^{K}p_{\theta}\bigl(x^{R_k}\mid z_{k-1}\bigr)\Bigr],
\qquad
\log p_\theta(x)\ge\E_{\nu}\Bigl[\sum_{k=1}^{K}\log p_{\theta}\bigl(x^{R_k}\mid z_{k-1}\bigr)\Bigr].
\label{eq:jensen}
\end{equation}
Each step scores only the marginal of the model's joint on the revealed subset $R_k$.

Factoring the distribution over reveal sequences as $\nu(R_{1:K})=\prod_{k=1}^{K}\nu(R_k\mid z_{k-1})$, we assume for the ELBO derivation that $\nu$ reads only which positions are still masked, not the revealed token values. The mask pattern of $z_{k-1}$ then depends only on $z_0$ and $R_{1:k-1}$, so $\nu(R_{1:K})$ does not depend on $x$; Equation~\eqref{eq:jensen} is the evidence lower bound with the reveal order as latent variable and $\nu$ itself as the variational distribution.

In the simplest case, each masked position is revealed independently with constant probability $r$:
\begin{equation}
\nu\bigl(R\mid z\bigr)=r^{|R|}(1-r)^{|U(z)|-|R|},\qquad R\subseteq U(z).
\label{eq:reveal-law}
\end{equation}
After $k$ steps each position remains masked independently with probability $1-\alpha_k=(1-r)^k$. Because each term in Equation~\eqref{eq:jensen} depends only on the pair $(z_{k-1},R_k)$, the expectation over orders reduces to drawing $z$ by independently masking positions with probability $1-\alpha_{k-1}$ (written $\mathcal M_{\alpha_{k-1}}(x)$) and drawing $R\sim\mathcal B_r(z)$ by independently revealing each mask with probability $r$:
\begin{equation}
\log p_\theta(x)\ge\sum_{k=1}^{K}
\E_{z\sim\mathcal M_{\alpha_{k-1}}(x),\,R\sim\mathcal B_r(z)}
\bigl[\log p_\theta\bigl(x^{R}\mid z\bigr)\bigr].
\label{eq:elbo-explicit}
\end{equation}
Training needs no trajectory roll-out; we simply draw $k$ uniformly, sample $z$ and $R$ in closed form, and multiply by $K$.

More generally, given any increasing reveal schedule $\alpha_t$ from $\alpha_0=0$ to $\alpha_1=1$ on a grid $0=t_0<\dots<t_K=1$, step $k$ reveals each remaining mask independently with probability
\begin{equation}
r_k=\frac{\alpha_{t_k}-\alpha_{t_{k-1}}}{1-\alpha_{t_{k-1}}},
\qquad\text{equivalently}\qquad
1-\alpha_{t_k}=\prod_{j=1}^{k}\bigl(1-r_j\bigr),
\label{eq:schedule}
\end{equation}
with constant $r_k=r$ recovering the geometric schedule above. Equation~\eqref{eq:elbo-explicit} holds unchanged with $r$ replaced by $r_k$, and the backbone sees the schedule only through $\alpha$.

\subsection{Joint distribution over the revealed tokens}

We compare two choices for the subset probability $p_\theta(x^{R}\mid z)$ in Equation~\eqref{eq:elbo-explicit} or the one-step reveal objective below.

\paragraph{Factorized baseline.} Standard discrete diffusion predicts each revealed token separately,
\begin{equation}
p_\theta\bigl(x^{R}\mid z\bigr)=\prod_{i\in R}u_i(x_i;z),
\label{eq:factorized}
\end{equation}
where $u_i(x_i;z)$ is the backbone's softmax probability. When only one token is revealed per step, this gives an any-order autoregressive model. Yet the factorization is also the entire limitation: the tokens a step reveals are conditionally independent given $z$.

\paragraph{Our linear-chain CRF.}
We keep the backbone's token probabilities $u_i$ and add pairwise compatibility factors $K_i$ between adjacent positions (favoring pairs like ``cat meow'' over ``cat bark''), defining a linear-chain conditional random field (CRF) \citep{crf2001}:
\begin{equation}
p_\theta(x\mid z)=\frac{1}{Z}\prod_{i=1}^{L}u_i(x_i;z)\prod_{i=1}^{L-1}K_i(x_i,x_{i+1};z),
\label{eq:crf}
\end{equation}
where already-revealed positions $i\notin U(z)$ are clamped to $x_i=z_i$ via $u_i(c;z)=\ind{c=z_i}$. For any subset $R\subseteq U(z)$, define the partition function
\begin{equation}
Z(R)=\sum_{x^{U(z)\setminus R}}\ \prod_{i=1}^{L}u_i(x_i;z)\prod_{i=1}^{L-1}K_i(x_i,x_{i+1};z),
\label{eq:partition}
\end{equation}
which sums over the remaining unrevealed positions while fixing the tokens at $R$ to $x^{R}$, so $Z=Z(\emptyset)$. Scoring a revealed subset is then exact marginalization, given by the ratio
\begin{equation}
p_\theta\bigl(x^{R}\mid z\bigr)=\frac{Z(R)}{Z}.
\label{eq:subset-ratio}
\end{equation}
A clamped position splits the chain into independent segments, so the CRF couples tokens only within runs of consecutive masks, which shorten as generation proceeds. At inference time, sampling $x^{R_k}\sim p_\theta(x^{R_k}\mid z_{k-1})$ needs no separate marginal for $R_k$. We draw one full clean sequence $x\sim p_\theta(\cdot\mid z_{k-1})$ by exact forward-filtering backward-sampling and reveal the chosen positions $R_k$, under any step budget or reveal rule (including confidence-based decoding).

\paragraph{Uniform corruption (Duo).}
Duo replaces tokens rather than masking them, so no position is known to be clean, $U(z)$ is the whole sequence, and nothing is clamped. Each observed $z_i$ acts as noisy evidence about the clean token, so the per-token factor $u_i$ combines the backbone's clean-token probability $\pi_i$ with the uniform corruption likelihood,
\begin{equation}
u_i(c;z)\propto\pi_i(c;z)\bigl[(1-\alpha)+\alpha\lvert\mathcal V\rvert\,\ind{c=z_i}\bigr].
\label{eq:duo-unary}
\end{equation}
Nothing else changes w.r.t.\ the head. The pair factors and exact inference stay the same; a reverse step draws a clean sequence $x\sim p_\theta(\cdot\mid z)$ and applies Duo's reverse transition independently at each position (Appendix~\ref{app:implementation}).

\subsection{Low-rank contextual parameterization of transitions}

A linear-chain CRF permits exact normalization, marginalization, and sampling,
but storing dense pairwise tables $K_i$ would require $O(L|\mathcal V|^2)$
entries, far too large for language-model vocabularies. We therefore write each
pair factor as one plus a nonnegative low-rank product of dimension
$\rho$:
\begin{align}
K_i(c,d;z)&=1+\rho\,\eta_i(z)\sum_{a=1}^{\rho}A_a(c)B_a(d),
\label{eq:pair}\\
A(c)&=\mathrm{ReLU}\bigl(W_L^\top\bar e_c+b_L\bigr),\\
B(c)&=\mathrm{ReLU}\bigl(W_R^\top\bar e_c+b_R\bigr),
\label{eq:features}
\end{align}
where $\bar e_c$ is the unit-normalized row of the backbone's frozen output
embedding matrix for token $c$. Because $\bar e_c$ depends on the token alone,
$A$ and $B$ are shared across all positions and cached once per backbone, while
the ReLU keeps every feature nonnegative without normalizing over the
vocabulary. The weights $W_L,W_R$ and biases $b_L,b_R$ learn which vocabulary
items are compatible, while a scalar gate sets its strength at each edge from
the backbone's final hidden state $h_i(z)$,
\begin{equation}
\eta_i(z)=\exp\bigl\{s+2\tanh\bigl[(w^\top h_i(z)+b)/2\bigr]\bigr\}.
\label{eq:gate}
\end{equation}
We use $\rho=16$ for our frozen-backbone heads (72k--135k trainable parameters
while the backbone stays frozen) and $\rho=64$ for the shared multi-task head
trained with LoRA adapters. As $\eta_i\to 0$, $K_i\to 1$ and we revert to
independent tokens; initializing $s=-3$ sets $\eta_i=e^{-3}\approx 0.05$, so
the head starts close to the frozen independent model (parameterization and
initialization details in Appendix~\ref{app:implementation}).

\begin{figure}[t]
  \centering
  \includegraphics[width=\linewidth]{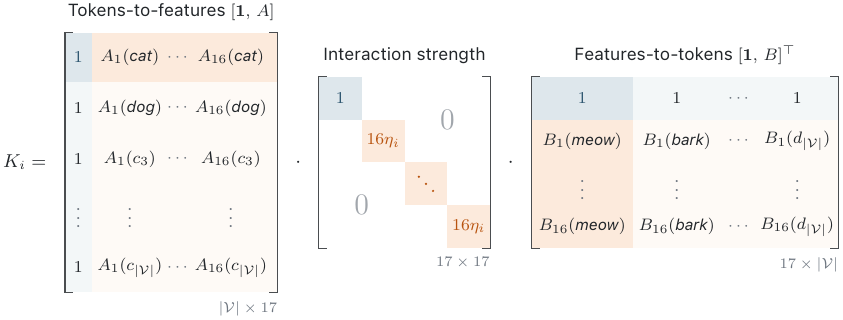}
  \caption{\textbf{Rank-17 factorization of the pair factor $K_i$.}
  Adding a constant $1$ channel (blue) to the $\rho=16$ learned feature
  channels (orange) factors $K_i$ into $|\mathcal V|\times 17$, $17\times 17$,
  and $17\times|\mathcal V|$ matrices (Equation~\eqref{eq:pair}); the
  highlighted \emph{cat} row and \emph{meow} column give
  $K_i(\text{\emph{cat}},\text{\emph{meow}};z)$.}
  \label{fig:pair-factor}
\end{figure}

\needspace{5\baselineskip}
The constant $1$ in Equation~\eqref{eq:pair} keeps every pair weight positive
and adds one rank-one component, yielding the $\rho+1=17$ factorization in
Figure~\ref{fig:pair-factor}. Passing a length-$|\mathcal V|$ forward message
across edge $i$ avoids any $|\mathcal V|\times|\mathcal V|$ matrix multiply: we
project the message through the $|\mathcal V|\times 17$ token-to-feature matrix,
scale the 16 feature sums by $\rho\,\eta_i(z)$, and project back through the
$17\times|\mathcal V|$ feature-to-token matrix. Exact dynamic programming for
normalization, marginalization, and joint sampling therefore costs
$O(L|\mathcal V|)$ instead of $O(L|\mathcal V|^2)$
(Appendix~\ref{app:implementation}). In Appendix~\ref{app:unified}, we place
our CRF head, CoDD \citep{codd2026}, and tensor-train diffusion (TTD;
\citealp{tensortrain2026}) in a single unified framework.

\subsection{A one-step reveal objective}
\label{sec:reveal-objective}

Why not train the CRF head directly with the finite-step ELBO in Equation~\eqref{eq:elbo-explicit}? When each masked position is revealed independently with probability $r$, any single missing token is scored with probability $r$, whereas a pair of missing tokens is scored together only with probability $r^2$. On an ambiguous pair like ``cat meow'' versus ``dog bark'' with equal single-word marginals, scoring one word cannot tell a factorized model from the true joint --- only revealing both tests whether they agree. The ELBO therefore weights single-token errors by $r$ and pairwise dependence errors by $r^2$, so at small reveal rates it barely supervises token dependence (Appendix~\ref{app:theory}, Figure~\ref{fig:mechanism}).

A direct fix is to score all missing tokens at once instead of a random subset $R$. Because $p_\theta(x^{U(z)}\mid z)\le p_\theta(x^{R}\mid z)$ for every $R\subseteq U(z)$, replacing $R$ by $U(z)$ in Equation~\eqref{eq:elbo-explicit} still gives a valid lower bound on $\log p_\theta(x)$, while supervising every missing pair on every update:
\begin{equation}
\log p_\theta(x)\ge\sum_{k=1}^{K}\ \E_{z\sim\mathcal M_{\alpha_{k-1}}(x)}
\bigl[\log p_\theta\bigl(x^{U(z)}\mid z\bigr)\bigr].
\label{eq:one-step}
\end{equation}
It is also cheaper to compute, since $Z(U(z))$ is simply the unnormalized weight of the clean sequence $x$ and each update needs only one dynamic-programming pass for $Z$ rather than two.

Equation~\eqref{eq:one-step} still depends on a specific step count $K$ and schedule $\alpha$. To train one head for any budget, we sample the masked count $m\in\{1,\dots,L\}$ uniformly, mask a random subset $U$ of size $m$ to form $z$, and minimize the average joint NLL per masked token:
\begin{equation}
\mathcal L_{\mathrm{all}}=\E_{x}\left[\frac1L\sum_{m=1}^{L}\ \E_{U}\Bigl[-\frac1m\log p_\theta\bigl(x^{U}\mid z\bigr)\Bigr]\right].
\label{eq:reveal-all}
\end{equation}
This \emph{reveal-all} objective matches the geometric schedule in Equation~\eqref{eq:one-step} up to a constant factor: because $m_k=L(1-r)^{k-1}$ shrinks geometrically, the schedule spends $\propto 1/m$ steps near $m$ masks, yielding the same $1/m$ weighting without fixing $K$ or $r$. One fitted head thus serves every budget while the decoder chooses how many tokens to reveal per step. For Duo, we instead sample $\alpha\in[0.001,1)$ uniformly and score the complete clean sequence per token.

Lean 4 proofs of the reveal-order ELBO, exact low-rank CRF inference and sampling, and the $r^2$ attenuation bound (including sharpness inside our rank-16 ReLU head) are provided in our repository.

\newpage
\section{Experiments}
\label{sec:experiments}

The central question for our work is whether a small head can compensate for taking fewer denoising steps by coordinating token choices within each step. We directly examine each of our contributions: how far we shift the speed--quality tradeoff, the benefit of revealing all missing tokens during training, and the gains from coordinating token choices. We use four frozen backbones: iLLaDA Base (8B), Dream Base (7B), SDLLM-MDLM Base (1.7B), and SDLLM-Duo Base (1.7B) \citep{illada2026,dream2025,sdllmmdlm2026,sdllmduo2026}. The first three use absorbing masking while Duo uses uniform corruption.

\begin{table}[!htbp]
  \centering\small
  \setlength{\parskip}{0pt}
  \renewcommand{\arraystretch}{.90}
  \caption{\textbf{Faster generation and gains beyond factorized adaptation.}
  GPT-2 NLL is per token, Qwen NLL per byte (lower is better), and time is
  seconds per continuation.
  \textbf{A:} Operating points with half as many steps as Native and their
  measured speedup in throughput.
  \textbf{B:} Fresh heads trained on identical data and corruptions (24,576
  updates) on SDLLM-MDLM; the CRF (71.9k parameters) and factorized adapter
  (71.8k) have matched size, and CRF independent marginals uses the same CRF.}
  \label{tab:frontier-summary}
  \label{tab:factorized-adapter}
  \medskip
  \makebox[\linewidth][l]{\textbf{A}\quad\textbf{Better scores with half the steps}\hfill \textit{Four backbones}}\par\smallskip
  \input{data/frontier_table.tex}
  \par\vspace{3pt}
  \makebox[\linewidth][l]{\textbf{B}\quad\textbf{Matched training exposure}\hfill \textit{SDLLM-MDLM}}\par\smallskip
  \input{data/factorized_adapter_table.tex}
\end{table}

\paragraph{Evaluation.}
We generate 256-token continuations from 32-token prefixes at temperature 1.0 unless stated otherwise, drawn from the same 1,024 held-out FineWeb texts \citep{fineweb2024} tokenized by each backbone's own tokenizer. \emph{Native} is the factorized backbone with the same reverse process and reveal schedule as the CRF. We score each continuation with GPT-2-large NLL per token and Qwen2.5-7B NLL per UTF-8 byte \citep{gpt22019,qwen2025}; lower scores indicate better agreement with these external text models. Runtime is generation time after warmup on one LUMI MI250X card, divided by the eight continuations in a batch, giving a throughput measure. We report pointwise 95\% bootstrap confidence intervals, resampled across prompts (paired across methods) for NLL and across batches for runtime. Appendix~\ref{app:experiments} has training histories, full results, and further details.

\subsection{Joint prediction improves the quality--runtime frontier}
\label{sec:frontier-results}

Joint prediction adds computation to each denoising step, but can reduce
the number of steps needed to obtain good text. Figure~\ref{fig:frontiers}
shows that this tradeoff is favorable on all four backbones. At the
operating points in Table~\ref{tab:frontier-summary}A, joint discrete
diffusion obtains better scores under both evaluators with half as many
backbone calls as Native. The extra cost per step is approximately 5--9\%,
so the reduction in calls translates into $1.84$--$1.91\times$ higher
measured throughput. Example generations appear in Appendix
Table~\ref{tab:example-generations}.

These gains are obtained with a single fitted head per backbone, reused
across generation budgets. In a separate comparison on SDLLM-MDLM, joint
discrete diffusion has significantly lower NLL under both evaluators and lower runtime
than tensor-train joint modeling at all six budgets from 4 to 64 calls (Appendix~\ref{app:tt-comparison}).

\paragraph{Quality beyond lower token entropy.}

\begin{figure}[t]
  \centering
  \includegraphics[width=\linewidth,trim=4.5pt 0pt 1.5pt 0pt,clip]{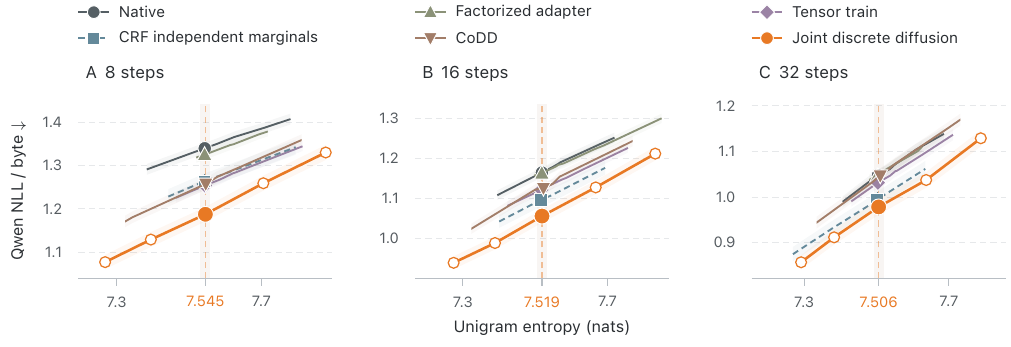}\par
  \vspace{-3pt}
  \caption{\textbf{Quality beyond lower token entropy.}
  Qwen2.5-7B NLL versus unigram entropy across temperature sweeps on
  SDLLM-MDLM 1.7B (1,024 documents, 256-token continuations; 95\% bootstrap
  intervals). Filled markers compare all methods at matched entropy (dashed
  orange line: JoDD at $T=1$); hollow circles show additional JoDD
  temperatures. See also Appendix~\ref{app:temperature}.}
  \vspace{4pt}
  \label{fig:entropy-matched}
\end{figure}

Lower evaluator NLL can often accompany a less varied token distribution. We
therefore sweep backbone-logit temperature on the matched SDLLM-MDLM models of
Table~\ref{tab:factorized-adapter}B (plus a CoDD head trained on the same
examples and update budget) across 8, 16, and 32 steps on the full
1,024-document evaluation set. At every budget, joint discrete diffusion stays significantly below every baseline across the sweep, including when each baseline's
temperature is matched to JoDD ($T=1$) in corpus unigram entropy
(Figure~\ref{fig:entropy-matched}). The same advantage holds under GPT-2-large as evaluator and using other models (Appendix~\ref{app:temperature}).

\subsection{Math reasoning and code generation}
\label{sec:reasoning-code}

We next evaluate a single iLLaDA 8B checkpoint with a more expressive rank-64 CRF head and
low-rank adapters \citep{hu2021lora} across three tasks. The same head and
adapters are used for all tasks and decoding budgets. We train with the reveal-all objective on text and intermediate states from Native math and code
generations, keeping the original backbone weights fixed.

We use standard few-shot settings: eight-shot chain-of-thought prompts for
all 1,319 GSM8K math problems \citep{cobbe2021gsm8k} and three-shot prompts
for 498 MBPP coding problems \citep{austin2021mbpp}.\footnote{MBPP test questions
216 and 217 duplicate questions 872 and 602 in its original training split.
Our model was trained on these examples, so all methods are evaluated on
the remaining 498 test questions.} GSM8K measures final answer accuracy;
MBPP measures whether one generated program passes all three tests,
including two unseen tests. We allow up to 1,024 generated tokens per problem.

\begin{figure}[!hb]
  \centering
  \vspace{7pt}
  \includegraphics[width=\linewidth,trim=4.5pt 0pt 1.5pt 0pt,clip]{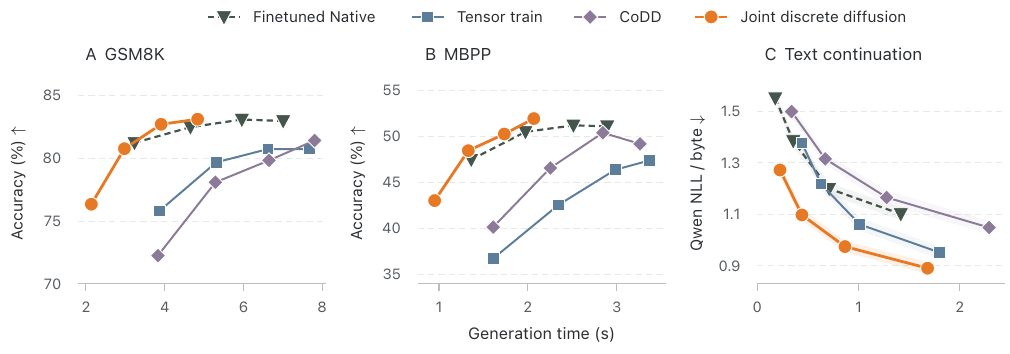}\par
  \vspace{-1pt}
  \caption{\textbf{GSM8K, MBPP, and text continuation with iLLaDA 8B.}
  Each method uses a single head across all tasks and decoding
  budgets.
  Error bars and shading in C show pointwise 95\% confidence intervals.
  Appendix Table~\ref{tab:shared-tokens-per-call} shows average tokens
  committed per backbone call.}
  \vspace{4pt}
  \label{fig:shared-frontiers}
\end{figure}

For math and code, the decoder chooses how many tokens to reveal after
each backbone call. It fixes one high-confidence token, conditions the
joint on that choice, then accepts a group of further tokens whose
conditional probability under the model is at least $1-r$, with backbone
logits scaled to temperature 0.5. Smaller $r$ requires greater confidence
before revealing a group. Varying $r$ gives the accuracy--runtime curves
in Figure~\ref{fig:shared-frontiers}. Text continuation uses the same
checkpoint with fixed denoising budgets.

On GSM8K, JoDD reaches 83.12\% accuracy in 4.84 seconds
per answer, matching finetuned Native's 83.09\% in 5.96 seconds ($1.23\times$
faster).
On MBPP, it reaches 51.94\% in 2.07 seconds, compared with 51.20\% in 2.51
seconds for finetuned Native ($1.21\times$ faster). Neither CoDD nor tensor
train improves the quality--efficiency frontier over the baseline (Figure~\ref{fig:shared-frontiers}),
while JoDD keeps a clear advantage across math, code, and text.

\subsection{The learned dependence is mainly local}
\label{sec:locality-results}

\begin{figure}[!htbp]
  \centering
  \includegraphics[width=\linewidth,trim=10bp 6bp 6bp 5bp,clip]{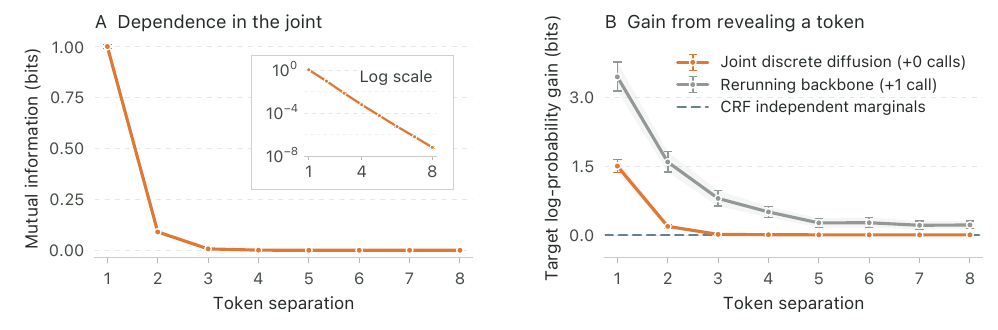}
  \caption{\textbf{Local dependence and predictive gain between backbone calls.}
  \textbf{A:} Mutual information versus token separation under the iLLaDA 8B
  joint head (inset: log scale).
  \textbf{B:} Target log-probability gain after revealing one true token,
  either by conditioning the cached joint (+0 calls) or rerunning the backbone
  (+1 call).
  Measured on 256 held-out documents (95\% bootstrap intervals;
  Appendix~\ref{app:locality}).}
  \label{fig:locality}
\end{figure}

Although the CRF only places pairwise factors between adjacent positions, the
chain couples the full sequence and can represent longer-range dependence. We examine how far this
dependence extends in the fitted iLLaDA head using 256 held-out documents
with initially masked 128-token continuations. Mutual information under
the joint is 1.00 bit between adjacent tokens, but already falls to
approximately 0.007 bits at a separation of three tokens
(Figure~\ref{fig:locality}A). In other words, tokens three positions apart share less than 1\% as much information as adjacent tokens. The straight line in the log scale plot clearly suggests that dependence decays exponentially with token separation.

To see whether this dependence is useful for prediction, we reveal one correct token and measure the change in a held-out target token's log probability. The joint can incorporate this token by conditioning its existing distribution, without another backbone evaluation. We observe its predictive gain is concentrated near the revealed token; rerunning the backbone gives larger gains over longer distances (Figure~\ref{fig:locality}B). The head therefore coordinates nearby choices between backbone evaluations, while the backbone remains important for propagating evidence over longer distances. Consistent with this, cutting the chain into short independent blocks retains nearly all of the gain, while extending it across the full sequence barely changes generation quality or the range of dependence (Appendix~\ref{app:locality}).

\subsection{Direct supervision of the joint improves generation}
\label{sec:objective-results}
To isolate the training objective, we continue two ELBO-trained iLLaDA heads under either finite-step ELBO or reveal-all training. Each pair receives 12,288 additional updates from identical weights, examples, and corruption draws, holding architecture and training history fixed.

Reveal-all training substantially improves few-step generation under both evaluators for both starting heads (Appendix Figure~\ref{fig:objective}A). On 256 held-out prompts, Qwen NLL falls by 0.11 and 0.14 nats/byte across the two heads. Both reveal-all heads also outperform Native under both evaluators at approximately half its generation time, and achieve lower validation NELBO than continued ELBO training (Appendix Figure~\ref{fig:mechanism-language}B).

A small-reveal training loss can even prefer the factorized baseline over a much stronger joint model. On 256 held-out documents, our iLLaDA head from Figure~\ref{fig:frontiers} predicts the full missing sequence far better than Native: 2.175 versus 2.403 nats per missing token when all masks are revealed ($r=1$). Yet on the exact same masked inputs, scoring only small random subsets at $r=1/8$ gives Native a slightly lower NLL per expected revealed token (Appendix~\ref{app:general-density}, Figure~\ref{fig:objective}C). Because small reveals barely supervise token dependence (Section~\ref{sec:reveal-objective}), finite-step ELBO training can pull away from the better joint distribution.

\subsection{Joint sampling contributes beyond better marginals}
\label{sec:mechanism-results}

Even with independent samples, finetuning a model can improve generation by changing individual token probabilities, so better scores alone do not establish that coordinated sampling is useful. To isolate its contribution, we compare joint draws with \emph{CRF independent marginals}: independent draws from our fitted head's exact single-token distributions, preserving the marginals without dependence.

Joint sampling improves generation scores at 4--32 steps for iLLaDA, MDLM, and Dream (Appendix Figure~\ref{fig:objective}B; e.g., lowering four-step iLLaDA Qwen NLL by 0.135 nats/byte). Improved marginals account for much of the gain over Native, and the coordination gain varies by backbone and budget.

In a separate experiment on SDLLM-MDLM, we train a fresh CRF and a factorized adapter with matched capacity ($\approx$72k parameters) and 24,576 updates. Joint sampling outperforms both the adapter and CRF independent marginals under both evaluators at 8, 16, and 32 steps (Table~\ref{tab:factorized-adapter}B, paired intervals excluding zero). A comparably sized factorized head hence does not reproduce the gains from joint prediction and only improves slightly over the frozen model (Appendix~\ref{app:factorized-adapter}).

\subsection{Human preference}
\label{sec:human-preference}

To check whether lower NLL actually translates into better text for human
readers, we run a blinded study on iLLaDA 8B in an LLM arena. Reviewers read a
prompt and the first 60 words of two continuations and choose a winner or a
tie. Across 320 comparisons from 16 reviewers, we compare JoDD against
baselines at both matched and larger generation budgets.

\begin{figure}[!hb]
  \vspace{10pt}
  \centering
  \includegraphics[width=\linewidth,trim=1bp 0 1bp 0,clip]{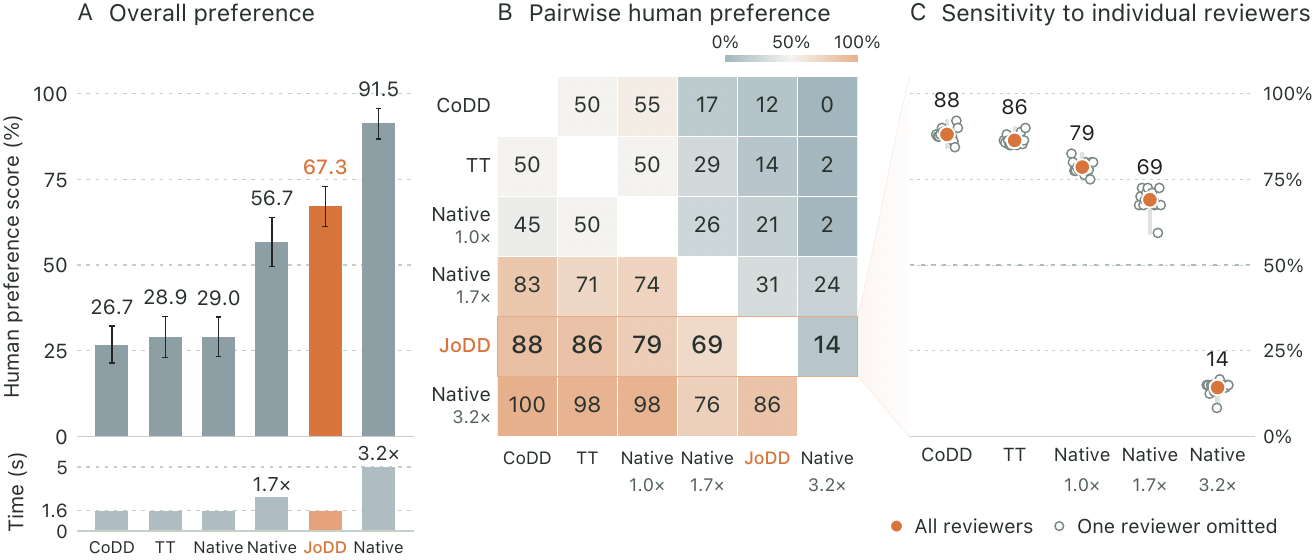}\par
  \vspace{-1pt}
  \caption{\textbf{Human preference for text continuations.}
  \textbf{A:} Preference averaged equally over opponents, with generation time below.
  \textbf{B:} Preference for the row model over the column model.
  \textbf{C:} Preference for JoDD over each baseline, using all reviewers (orange) or omitting one at a time (gray).
  Ties count as half a win. Error bars in A are 95\%
 confidence intervals over comparisons. Native denotes finetuned Native. Results use 320 comparisons from 16 participants.}
  \label{fig:human-preference}
\end{figure}

At matched generation time, reviewers favor JoDD over
all three baselines: its preference scores are 79\% against finetuned
Native, 88\% against CoDD, and 86\% against tensor train
(Figure~\ref{fig:human-preference}B). It also scores 69\% against finetuned
Native taking $1.7\times$ as long. All four preferences remain above 50\%
when any single reviewer is omitted (panel C). At $3.2\times$ the generation
time, finetuned Native is finally preferred over JoDD (86\%;
Appendix~\ref{app:human-preference}).

\newpage
\section{Discussion}

Our results suggest that a small joint head can effectively reduce the number of backbone evaluations needed for diffusion language generation. We see gains across language modeling, math, and code (Figure~\ref{fig:shared-frontiers}). Human reviewers strongly prefer our continuations over the baselines at similar generation times (Figure~\ref{fig:human-preference}). The joint head helps in two ways: it improves individual token predictions and coordinates tokens sampled together. Both contribute to better generation, although their importance varies across backbones and decoding budgets. The independent-marginal comparisons show that better individual predictions alone do not explain the full benefit.

Our measurements of token locality suggest a division of work between the backbone and the joint head (Figure~\ref{fig:locality}). In the head analyzed there, dependence is concentrated among nearby tokens, and conditioning on a newly revealed token mainly improves the nearby predictions. In contrast, a new backbone evaluation helps propagate information over longer distances. These observations suggest that inexpensive local coordination can \textit{practically} and \textit{efficiently} complement the predictions supplied by the backbone.

The training objective helps determine how strongly this dependence is supervised. When only small subsets are revealed, a model can predict individual tokens accurately while receiving relatively little penalty for errors in their dependence. Our reveal-all objective instead directly scores the complete missing sequence. Our controlled training comparisons and
the flip in model ranking with reveal size support the practical importance of this (Appendix Figure~\ref{fig:objective}A and C), and reveal-all training improves both generation quality and validation NELBO over continued ELBO training (Appendix Figure~\ref{fig:mechanism-language}B).

The mutual information between neighboring tokens goes from zero under independent sampling to about one bit in our model. With a small computational overhead, we can coordinate the tokens revealed in parallel: the cat can meow and the dog can bark. These results are the first proof that tractable joint prediction is a practical route to faster generation with dLLMs.

%% file: data/frontier_table.tex
\begin{tabular*}{\linewidth}{@{\extracolsep{\fill}}lrrrrrrr@{}}
\toprule
& \multicolumn{2}{c}{Steps} & \multicolumn{2}{c}{GPT-2 NLL $\downarrow$} & \multicolumn{2}{c}{Qwen NLL $\downarrow$} & \\
\cmidrule(lr){2-3}\cmidrule(lr){4-5}\cmidrule(lr){6-7}
Backbone & Native & Joint & Native & Joint & Native & Joint & Speedup \\
\midrule
iLLaDA & 32 & 16 & 5.088 & 4.692 & 1.069 & 0.977 & $\mathbf{1.91\times}$ \\
Dream & 32 & 16 & 5.396 & 5.094 & 1.170 & 1.099 & $\mathbf{1.91\times}$ \\
SDLLM-MDLM & 32 & 16 & 5.297 & 4.919 & 1.124 & 1.055 & $\mathbf{1.84\times}$ \\
SDLLM-Duo & 128 & 64 & 4.516 & 4.156 & 0.960 & 0.896 & $\mathbf{1.86\times}$ \\
\bottomrule
\end{tabular*}

%% file: data/factorized_adapter_table.tex
\begingroup
\setlength{\tabcolsep}{2.5pt}
\begin{tabular*}{\linewidth}{@{\extracolsep{\fill}}lrrr@{\hspace{10pt}}rrr@{\hspace{10pt}}rrr@{}}
\toprule
& \multicolumn{3}{c}{8 steps} & \multicolumn{3}{c}{16 steps} & \multicolumn{3}{c}{32 steps} \\
\cmidrule(lr){2-4}\cmidrule(lr){5-7}\cmidrule(l){8-10}
Method & GPT-2 & Qwen & Time (s) & GPT-2 & Qwen & Time (s) & GPT-2 & Qwen & Time (s) \\
\midrule
Native & 6.536 & 1.407 & 0.169 & 5.839 & 1.252 & 0.339 & 5.354 & 1.139 & 0.678 \\
Factorized adapter & 6.516 & 1.378 & 0.188 & 5.806 & 1.223 & 0.376 & 5.318 & 1.111 & 0.752 \\
Tensor-train (rank 4) & 6.202 & 1.284 & 0.583 & 5.596 & 1.152 & 0.751 & 5.122 & 1.057 & 1.093 \\
CRF independent marginals & 5.944 & 1.285 & 0.202 & 5.133 & 1.107 & 0.405 & 4.636 & 0.995 & 0.809 \\
Joint discrete diffusion & \textbf{5.538} & \textbf{1.187} & 0.184 & \textbf{4.919} & \textbf{1.056} & 0.368 & \textbf{4.553} & \textbf{0.978} & 0.736 \\
\bottomrule
\end{tabular*}
\endgroup

%% file: appendix.tex
\section{Dependence supervision under partial reveals}
\label{app:theory}

In a partial-reveal ELBO step (Equation~\eqref{eq:elbo-explicit}), each masked
token is revealed independently with probability $r$. Any single token is
therefore scored with probability $r$, whereas a pair of tokens is scored
together only with probability $r^{2}$. Here we formalize this $r^{2}$
attenuation on a chain and illustrate its effect on optimization. Lean 4 proofs
of Theorem~\ref{thm:chain}, its non-Markov projection bound, and the rank-16
binary sharpness construction below are included in \texttt{lean/} of our
repository.

Fix a corrupted input $z$ with masked positions $U=\{1,\dots,m\}$, and let
$p(x^{U}\mid z)$ and $q(x^{U}\mid z)$ be the true and model conditional
distributions (both strictly positive on a finite vocabulary), with marginals
$p_R$ and $q_R$ on any $R\subseteq U$. Because the reveal set
$R\sim\mathcal B_r(z)$ is chosen independently of the token values $x^{U}$
(excluding adaptive policies that inspect sampled tokens), the expected
negative log-likelihood $-\E_{R,p}[\log q_R(x^{R})]$ exceeds the data entropy
$-\E_{R,p}[\log p_R(x^{R})]$ by the average subset KL divergence
\begin{equation}
D_r(p\Vert q)=\E_{R\sim\mathcal B_r(z)}\bigl[\KL(p_R\Vert q_R)\bigr],
\label{eq:Dr}
\end{equation}
whereas the reveal-all objective ($r=1$) minimizes $\KL(p\Vert q)$ directly.

\subsection{Chain bound}
\label{app:chain-proof}

\begin{theorem}
\label{thm:chain}
If $p$ and $q$ are positive Markov distributions on the same ordered path,
\begin{equation}
r^{2}\,\KL(p\Vert q)\ \le\ D_r(p\Vert q)\ \le\ \KL(p\Vert q).
\label{eq:chain-bound}
\end{equation}
The factor $r^{2}$ is sharp, already for a binary pair.
\end{theorem}

\paragraph{Proof.}
Factor $p(x)=p_1(x_1)\prod_{i<m}p_{i+1\mid i}(x_{i+1}\mid x_i)$ and likewise
for $q$, writing $p_{j\mid i}$ and $q_{j\mid i}$ for multistep conditionals
($i<j$). For any nonempty $R=\{j_1<\cdots<j_k\}$, marginalizing out the
unrevealed positions preserves the Markov structure, so the chain rule of KL
divergence gives
\begin{equation}
\KL(p_R\Vert q_R)=\KL(p_{j_1}\Vert q_{j_1})
+\sum_{\ell=1}^{k-1}\E_{p_{j_\ell}}\KL\bigl(p_{j_{\ell+1}\mid j_\ell}\Vert q_{j_{\ell+1}\mid j_\ell}\bigr),
\label{eq:subchain-kl}
\end{equation}
where every term is nonnegative. Let $A=\KL(p_1\Vert q_1)$ and
$B_i=\E_{p_i}\KL(p_{i+1\mid i}\Vert q_{i+1\mid i})$, so that
$\KL(p\Vert q)=A+\sum_{i<m}B_i$. Whenever $1\in R$ (probability $r$), we have
$j_1=1$; whenever both $i,i+1\in R$ (probability $r^{2}$), they are necessarily
consecutive in $R$. Dropping all remaining nonnegative terms gives
\begin{equation}
D_r(p\Vert q)\ \ge\ rA+r^{2}\sum_{i<m}B_i\ =\ r^{2}\KL(p\Vert q)+(r-r^{2})A\ \ge\ r^{2}\KL(p\Vert q).
\label{eq:chain-strong}
\end{equation}
For the upper bound, marginalization cannot increase KL divergence, so
$\KL(p_R\Vert q_R)\le\KL(p\Vert q)$ for every $R$ (even without the Markov
assumption); averaging over $R$ yields $D_r(p\Vert q)\le\KL(p\Vert q)$.
Sharpness is shown next. $\square$

\paragraph{Beyond Markov data.}
If $p$ is an arbitrary positive distribution while the model $q$ is Markov on
the path, convexity of KL divergence gives the same lower bound for the chain
projection $p^{\mathrm{ch}}$ matching $p$'s singleton and adjacent-pair
marginals \citep{chow1968}:
$D_r(p\Vert q)\ge r^{2}\KL(p^{\mathrm{ch}}\Vert q)$, with the residual
$\KL(p\Vert p^{\mathrm{ch}})$ outside the chain family.

\subsection{Binary pair example and optimization}
\label{app:pair}

On binary variables $x,y\in\{-1,+1\}$, consider the correlated pair
\begin{equation}
p_\gamma(x,y)=\tfrac14\,(1+\gamma xy),\qquad 0<\gamma<1.
\end{equation}
Every $p_\gamma$ has uniform singleton marginals, so empty and single-token
reveals cannot distinguish $p_{\gamma_\star}$ from $p_\gamma$. Only revealing
both positions ($R=\{1,2\}$, probability $r^2$) contributes, attaining the
lower bound of Theorem~\ref{thm:chain}:
\begin{equation}
D_r\bigl(p_{\gamma_\star}\Vert p_\gamma\bigr)=r^{2}\,\KL\bigl(p_{\gamma_\star}\Vert p_\gamma\bigr).
\label{eq:pair-sharp}
\end{equation}

\paragraph{Realization in our rank-$\rho$ head.}
This pair lies inside our rank-$\rho$ family
(Equations~\eqref{eq:pair}--\eqref{eq:gate}) for any even $\rho$ (such as
$\rho=16$). Using scalar embeddings $\bar e_x=x$, set half the entries of
$W_L,W_R$ to $+\delta/\rho$ and half to $-\delta/\rho$ ($0<\delta<1$), and set
every bias entry of $b_L,b_R$ to $1/\rho$. Each feature is then
$A_a(x)=B_a(x)=\mathrm{ReLU}\bigl((1\pm\delta x)/\rho\bigr)=(1\pm\delta x)/\rho>0$,
so a direct sum gives $\rho\sum_a A_a(x)B_a(y)=1+\delta^2 xy$. With uniform
token probabilities $u_i$ and constant gate $\eta>0$ (zero gate weights, $s=\log\eta$), the pair
factor $K(x,y)=1+\eta(1+\delta^2 xy)$ normalizes to $p_\gamma$ with
$\gamma=\eta\delta^2/(1+\eta)$; choosing any $\delta^2>\gamma$ and
$\eta=\gamma/(\delta^2-\gamma)$ realizes any $\gamma\in(0,1)$.

\begin{figure}[!htbp]
\centering
\includegraphics[width=\linewidth,trim=9bp 0 6bp 0,clip]{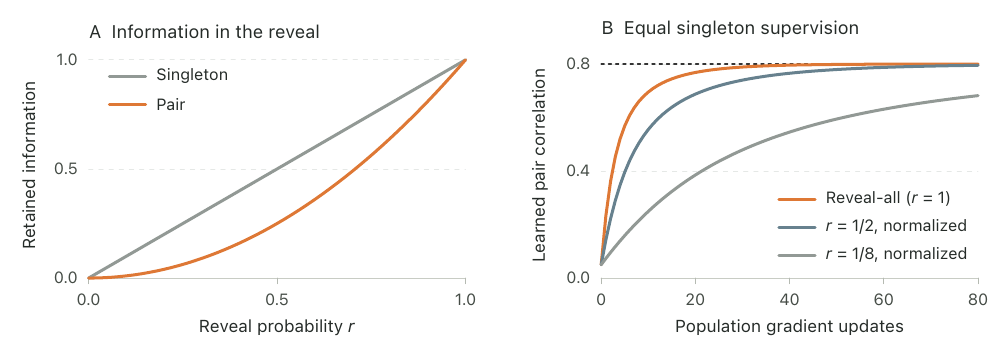}
\caption{\textbf{Small reveals weaken supervision of dependence.}
\textbf{A:} Relative Fisher information retained by revealing a biased
singleton ($r$) versus a correlated binary pair ($r^2$).
\textbf{B:} Exact population gradient descent on the pair correlation
($\gamma_\star=0.8$) from $\gamma_0=0.05$, after dividing each partial-reveal
loss by $r$ to match singleton supervision ($r=1$ is reveal-all).}
\label{fig:mechanism}
\end{figure}

\paragraph{Fisher information and gradient descent.}
Compare the pair $p_\gamma$ with a biased singleton $s_\mu(u)=\tfrac12(1+\mu u)$,
for which $D_r(s_{\mu_\star}\Vert s_\mu)=r\,\KL(s_{\mu_\star}\Vert s_\mu)$.
Differentiating both KL identities twice at the truth shows that partial
reveals retain a fraction $r^2$ of the pair's Fisher information versus $r$ for
the singleton (Figure~\ref{fig:mechanism}A; \citealp{louis1982}):
\begin{equation}
\mathcal I_{\mathrm{pair},r}(\gamma)=\frac{r^{2}}{1-\gamma^{2}}
\qquad\text{versus}\qquad
\mathcal I_{\mathrm{single},r}(\mu)=\frac{r}{1-\mu^{2}}.
\end{equation}
Dividing the partial-reveal loss by $r$ matches the gradient scale for
singletons, but cannot restore missing co-observations: pair supervision stays
a factor $r$ weaker. Figure~\ref{fig:mechanism}B shows this directly in natural
coordinates $a=\operatorname{arctanh}\mu$ and $b=\operatorname{arctanh}\gamma$,
where the complete cross-entropies are $\log(2\cosh a)-\mu_\star a$ and
$\log(2\cosh b)-\gamma_\star b$ (up to constants). After dividing the
partial-reveal losses by $r$, exact population gradient descent runs
\begin{equation*}
a_{n+1}=a_n-\lambda\bigl(\tanh a_n-\mu_\star\bigr),\qquad
b_{n+1}=b_n-\lambda\,r\bigl(\tanh b_n-\gamma_\star\bigr),
\end{equation*}
shown for 80 steps from $\mu_0=\gamma_0=0.05$ toward $\mu_\star=0.6$ and
$\gamma_\star=0.8$ with $\lambda=0.25$ across $r\in\{1,\tfrac12,\tfrac18\}$.

\clearpage
\section{Exact inference and the variational bound}
\label{app:implementation}

Because our pair factor (Equation~\eqref{eq:pair}) has rank $H=\rho+1$ directly
in probability space, the CRF of Equation~\eqref{eq:crf} supports exact
normalization, marginalization, and joint sampling in linear sequence length
without forming a $|\mathcal V|\times|\mathcal V|$ pairwise matrix. The exact
inference, sampling, and reveal-order ELBO results below are also formalized in
Lean 4 in our repository.

\subsection{Exact inference and sampling}

Write the pair factor (Equation~\eqref{eq:pair}) as an inner product of
$H=\rho+1$ nonnegative features,
\begin{equation*}
K_i(c,c';z)=a(c)^\top D_i(z)\,b(c'),
\end{equation*}
where $a(c)=(1,A(c)^\top)^\top$ and $b(c)=(1,B(c)^\top)^\top$ add a leading $1$
to the learned features for the $+1$ term in $K_i$, and
$D_i(z)=\operatorname{diag}(1,\rho\,\eta_i(z),\dots,\rho\,\eta_i(z))$
($D_L=I$). Grouping Equation~\eqref{eq:crf} by position $i$ gives the
$H\times H$ matrices
\begin{equation}
G_i(c;z)=u_i(c;z)\,b(c)\,a(c)^\top D_i(z),
\qquad
M_i=\sum_{c\in\mathcal V} G_i(c;z).
\label{eq:jodd-core}
\end{equation}
With the boundary vector $e_1=(1,0,\dots,0)^\top$ (so $e_1^\top b(c)=1$ and
$a(c)^\top e_1=1$), each sequence's unnormalized weight is
$e_1^\top G_1(x_1;z)\cdots G_L(x_L;z)\,e_1$, and summing over all tokens gives
the partition function $Z[u]=e_1^\top M_1\cdots M_L e_1$.

\paragraph{Marginals, sampling, and reweighting.}
Forward--backward message passing gives exact singleton marginals using
$\lambda_i^\top=e_1^\top M_1\cdots M_{i-1}$ and
$\mu_i=M_{i+1}\cdots M_L e_1$ (rescaled at each step for stability):
\begin{equation}
p_\theta(x_i=c\mid z)
=\frac{1}{Z[u]}\,\lambda_i^\top G_i(c;z)\,\mu_i
=\frac{u_i(c;z)}{Z[u]}\,\bigl(\lambda_i^\top b(c)\bigr)\bigl(a(c)^\top D_i(z)\mu_i\bigr).
\end{equation}
For exact joint sampling, view each edge factor as a sum over $H$ latent edge
states (the constant term plus $\rho$ learned features). Conditioning on these
edge states decouples all tokens, so we sample the $H$-state chain backwards
using $\lambda_i$ and $M_i$, then draw each token independently given its two
neighboring edge states. More generally, multiplying each per-token factor $u_i$ by a
nonnegative per-token weight $f_i(c)$ replaces $Z[u]$ by $Z[u\odot f]$:
clamping $f_i(c)=\ind{c=x_i}$ on $R$ recovers $p_\theta(x^R\mid z)=Z(R)/Z$
(Equation~\eqref{eq:subset-ratio}), and setting $f_i(c)=C_i(y_i\mid c,z_i)$
gives the exact reverse-step probability $Z[u\odot C_y]/Z[u]$.

\paragraph{Parameters and cost.}
Our step-free head learns $W_L,W_R\in\mathbb R^{d\times\rho}$ (each column
parameterized by a unit direction and a positive log-scale $\exp(\ell_a)$),
biases $b_L,b_R\in\mathbb R^{\rho}$, gate weights $w\in\mathbb R^d$, and
scalars $b,s$, totaling $2d\rho+4\rho+d+2$ parameters (135,234 on iLLaDA,
118,338 on Dream, and 71,874 on SDLLM-MDLM/Duo at $\rho=16$; the shared
multi-task head uses $\rho=64$). We initialize biases and gate weights
to zero, set $s=-3$, and choose initial scales so each feature averages $1/\rho$
over the vocabulary. Because each $G_i(c;z)$ has rank one,
multiplying $M_i$ by a vector takes $O(|\mathcal V|H)$ without explicitly
forming $M_i$, so computing $Z[u]$ costs $O(L|\mathcal V|H)$
(Table~\ref{tab:unified}). When $H=17$ is small, our implementation caches
$b(c)a(c)^\top$ across positions so all $M_i$ are formed in one batched matrix
multiply.

\paragraph{Masking and uniform corruption.}
For absorbing-mask backbones, masked positions take the backbone's clean-token
probabilities (excluding the mask token), visible continuation tokens are
clamped, and the prefix conditions only the backbone (Dream applies its
standard one-token output shift). Sampling draws a clean joint completion and
reveals each masked position independently with probability $r$, giving reverse
transition $\nu(R\mid z)\,p_\theta(y^R\mid z)$ (Equation~\eqref{eq:reveal-law}).

For Duo's uniform corruption, the per-token factors $u_i$ combine the backbone's
clean-token probability with the corruption likelihood (Equation~\eqref{eq:duo-unary}).
Under uniform corruption with retention $\alpha$, a token transitions according
to $q_\alpha(b\mid a)=\alpha\ind{b=a}+(1-\alpha)/|\mathcal V|$. Between
retention levels $0\le\alpha_t\le\alpha_s\le1$ ($\alpha_t<1$, $\alpha_s>0$), we
draw a clean joint completion and apply the exact Bayes posterior of the
uniform forward chain $x\to z_s\to z_t$:
\begin{equation}
C_i(y\mid c,z)
=\frac{q_{\alpha_t/\alpha_s}(z\mid y)\,q_{\alpha_s}(y\mid c)}{q_{\alpha_t}(z\mid c)}.
\end{equation}
Setting $K_i\equiv1$ recovers Duo's native reverse transition.

\subsection{Finite-grid variational bound}
\label{app:finite-grid}

Section~\ref{sec:method} derives Equation~\eqref{eq:elbo-explicit} directly
from the reveal distribution. To see why it matches the standard discrete-diffusion ELBO
\citep{mdlm2024,shi2024simplified}, consider the corresponding forward masking
chain $q(z_{0:K-1}\mid x)$ from deterministic all-mask $z_0$
($p_\theta(z_0)=1$) to clean $z_K=x$, where step $j\in\{0,\dots,K-1\}$ reveals
$R_j\subseteq U(z_j)$ to move from $z_j$ to $z_{j+1}$. Given $x$, the masked
trajectory $z_{0:K-1}$ is determined one-to-one by the reveal sequence
$R_{0:K-1}$, so $q(z_{0:K-1}\mid x)=\nu(R_{0:K-1})$. Because each reverse step
factorizes as
$p_\theta(z_{j+1}\mid z_j)=\nu(R_j\mid z_j)\,p_\theta(x^{R_j}\mid z_j)$, the
schedule factor $\nu(R_{0:K-1})=\prod_{j=0}^{K-1}\nu(R_j\mid z_j)$ cancels
identically in the variational bound:
\begin{equation}
-\log p_\theta(x)
\le\E_q\!\left[\log\frac{q(z_{0:K-1}\mid x)}
{p_\theta(z_0)\prod_{j=0}^{K-1}p_\theta(z_{j+1}\mid z_j)}\right]
=\sum_{j=0}^{K-1}\E_q\bigl[-\log p_\theta(x^{R_j}\mid z_j)\bigr],
\end{equation}
recovering Equation~\eqref{eq:elbo-explicit}.

On the uniform $K$-step grid used in our ELBO comparisons ($\alpha_j=j/K$,
reveal probability $r_j=1/(K-j)$ at stage $j$), we estimate the per-token bound
$\mathcal L_{\mathrm{ELBO},K}=\tfrac1L\sum_{j=0}^{K-1}\E[-\log p_\theta(x^{R_j}\mid z_j)]$
during training by sampling a uniform stage $J\in\{0,\dots,K-1\}$ and averaging
two independent reveal draws $R^{(1)},R^{(2)}$ on $z_J$:
\begin{equation}
\widehat{\mathcal L}_{\mathrm{ELBO},K}
=-\frac{K}{2L}\sum_{b=1}^{2}\log p_\theta\bigl(x^{R^{(b)}}\mid z_J\bigr).
\label{eq:elbo}
\end{equation}
For a factorized model, each masked token enters $R$ with probability $r_J$, so
$\E[-\log p_\theta(x^R\mid z_J)\mid z_J]=r_J\,[-\log p_\theta(x^{U(z_J)}\mid z_J)]$,
making the subset ELBO equal to the reveal-all loss weighted by
$Kr_J/L=K/[L(K-J)]$. For a dependent model this equivalence breaks down
because partial reveals omit cross-token terms
(Section~\ref{sec:reveal-objective}).

\section{Related work and a unified view of chain-structured heads}
\label{app:closest-methods}
\label{sec:related}
\label{app:unified}
\label{app:joint-heads}

Masked diffusion models predict clean tokens from partially observed text
\citep{mdlm2024}. RADD identifies time-independent clean conditionals for
absorbing diffusion \citep{radd2025}, while Duo develops uniform-state diffusion
and consistency distillation \citep{duo2025}. SDLLM studies scaling across
these diffusion families \citep{sdllm2026}; Dream and iLLaDA provide larger
pretrained backbones \citep{dream2025,illada2026}.

\citet{sun2019fast} propose, among other things, a low-rank approximation to
the CRF transition matrix. Importantly, their parameterization allows fast
computation of the distribution numerator, but full-vocabulary normalization
remains intractable in practice. In contrast, our low-rank parameterization
makes exact full-vocabulary normalization tractable. Their low-rank restriction
applies to transition scores; exponentiating these scores does not generally
preserve low rank. They therefore approximate normalization using top-$k$
candidates at each position.

Several other recent heads replace the factorized model~\eqref{eq:factorized}
by a chain-structured distribution that can be normalized exactly: CoDD
\citep{codd2026} and tensor-train joint modeling (TTD;
\citealp{tensortrain2026}). All three are instances of a single form. For a
given state $z$,
\begin{equation}
p_\theta(x\mid z)=\frac{1}{Z}\,
\alpha^\top G_1(x_1;z)\,G_2(x_2;z)\cdots G_L(x_L;z)\,\beta,
\label{eq:tt}
\end{equation}
with boundary vectors $\alpha,\beta\in\mathbb R_{+}^{N}$ and nonnegative cores
$G_i\in\mathbb R_{+}^{N\times|\mathcal V|\times N}$, whose slice for token
value $c$ is the matrix $G_i(c;z)\in\mathbb R_{+}^{N\times N}$. This is a
nonnegative tensor train with bond dimension $N$. Every partition function $Z(R)$ in
Equation~\eqref{eq:partition} is a contraction of Equation~\eqref{eq:tt} in
which clamped positions contribute the slice $G_i(x_i;z)$ and summed positions
contribute $\sum_c G_i(c;z)$. In general this costs $O(L|\mathcal V|N^2)$.

Equation~\eqref{eq:tt} is also a hidden Markov model (HMM). Contract from the
right, $\psi_{L+1}=\beta$ and $\psi_i=\sum_c G_i(c;z)\,\psi_{i+1}$, and rescale
$G_i(c;z)_{jk}\leftarrow G_i(c;z)_{jk}\,\psi_{i+1,k}/\psi_{i,j}$ (states with
$\psi_{i,j}=0$ are removed). Then $\sum_{c,k}G_i(c;z)_{jk}=1$, so each entry is
the probability $p(x_i=c,\,s_i=k\mid s_{i-1}=j)$ of a joint emission and
transition over hidden states $s_i\in\{1,\dots,N\}$. For every $z$, each of the
three heads is therefore a position-inhomogeneous HMM over the clean tokens
with $N$ hidden states and emissions on transitions. They differ in how the
slices are parameterized, in which of their entries depend on $z$, and in the
positions over which the chain acts. The factorized model~\eqref{eq:factorized}
is the case $N=1$, $G_i(c;z)=u_i(c;z)$. Table~\ref{tab:unified} summarizes the
three heads.

\begin{table*}[!htbp]
\centering
\small
\setlength{\tabcolsep}{4.5pt}
\caption{\textbf{Chain-structured heads as nonnegative tensor trains / HMMs.}
Comparison with $N$ hidden states (Equation~\eqref{eq:tt}); the JoDD column
describes the CRF in Equation~\eqref{eq:crf}.}
\label{tab:unified}
\begin{tabular}{@{}llll@{}}
\toprule
 & CoDD & TTD & JoDD \\
\midrule
Hidden states $N$ & $1024$ & $4$ & $\rho+1$ ($17$ or $65$) \\
Slice $G_i(c;z)$ & $u_i(c)\operatorname{diag}(e(c))T$ & full, predicted & $u_i(c)\,b(c)a(c)^\top D_i(z)$ \\
Slice rank & full & full & one \\
$z$-dependence beyond $u_i$ & none & all $N^2|\mathcal V|$ entries & one scalar $\eta_i$ per edge \\
Hidden-state memory & yes & yes & no (Markov in tokens) \\
Contains the backbone & if $p_\omega$ uniform & at initialization & exactly, as $\eta\to0$ \\
Coupling across clamped tokens & yes & yes & no \\
Positions covered & 32-token windows & full sequence & full sequence \\
Cost per partition function & $O(W(N^2+N|\mathcal V|))$ & $O(L|\mathcal V|N^2)$ & $O(L|\mathcal V|N)$ \\
\bottomrule
\end{tabular}
\end{table*}

\paragraph{The CRF head (JoDD).}
From Equation~\eqref{eq:jodd-core}, our CRF takes the form~\eqref{eq:tt} with
$N=\rho+1$, $\alpha=\beta=e_1$, $D_L=I$, and rank-one slices
$G_i(c;z)=u_i(c;z)\,b(c)\,a(c)^\top D_i(z)$. Because every slice has rank one,
when $x_i$ is clamped the product in Equation~\eqref{eq:tt} factorizes at
position $i$, which is the separation noted after
Equation~\eqref{eq:subset-ratio}. In HMM terms, the next hidden state depends
on the current token alone and not on the previous hidden state, so the model
is Markov in the tokens. Summing a slice against a vector costs
$O(|\mathcal V|N)$, so every partition function costs $O(L|\mathcal V|N)$. Apart
from the token probabilities $u_i$, the only quantities that depend on $z$ are the $L-1$ scalar
gates $\eta_i(z)$. As $\eta_i\to0$, $K_i\to1$ and the factorized backbone is
recovered exactly.

\paragraph{CoDD.}
CoDD multiplies the backbone marginals by a learned HMM prior $p_\omega(x)$ of
the form
$\pi^\top\operatorname{diag}(e(x_1))\,T\,\operatorname{diag}(e(x_2))\,T\cdots\operatorname{diag}(e(x_L))\,\mathbf 1$,
with transition matrix $T\in\mathbb R_{+}^{N\times N}$ and emission vectors
$e(c)\in\mathbb R_{+}^{N}$. The product $p_\omega(x)\prod_i u_i(x_i;z)$ has the
form~\eqref{eq:tt} with $\alpha=\pi$, $N=1024$, and
$G_i(c;z)=u_i(c;z)\operatorname{diag}(e(c))\,T$ (without $T$ at $i=L$). Neither
$T$ nor $e$ depends on $z$: context enters only through $u_i$, and the
prior is fitted to a frozen backbone. The slices generically have full rank, so
the hidden state carries information past clamped tokens. Since $p_\omega$
carries its own singleton marginals, the product changes the backbone marginals
even where no coupling is needed; the factorized model is recovered only when
$p_\omega$ is uniform. CoDD applies the chain within windows of $W=32$
positions (the current block for LLaDA, the tokens selected for decoding for
Dream) and only below a mask-ratio threshold, at a cost of
$O(W(N^2+N|\mathcal V|))$ per window. CoDD also pairs its circuit with a
window-based decoding scheduler; on 128 GSM8K questions with frozen
Dream-v0-Instruct-7B and the released Dream-GSM circuit (64 calls, four seeds),
Native scores $35.16\%$, whereas CoDD's scheduler reaches $53.13\%$ ($+17.97$
percentage points, 95\% CI $[10.16,25.78]$) identically with or without the
circuit.\label{app:scheduler}

\paragraph{TTD.}
TTD predicts every core from the backbone. All $N^2|\mathcal V|$ entries of
$G_i(\cdot\,;z)$ are outputs of the final layer at each position, normalized so
that $\sum_{c,k}G_i(c;z)_{jk}=1$, with $N=4$ for text. The slices are
generically full rank and depend on $z$, so the hidden state both has memory
and is contextual. The factorized model is the case $N=1$ and is matched only
at initialization. The cost is $O(L|\mathcal V|N^2)$ per partition function, with an
output head of size $N^2|\mathcal V|$ per position. The tensor-train code also
offers an approximate inference shortcut in which an auxiliary head predicts
sums over the vocabulary.

\clearpage
\section{Experimental details and additional results}
\label{app:experiments}
\begingroup
\setlength{\textfloatsep}{10pt plus 2pt minus 2pt}
\setlength{\floatsep}{8pt plus 2pt minus 2pt}
\setlength{\intextsep}{8pt plus 2pt minus 2pt}

\subsection{Experimental setup}
\label{app:head-training}

\paragraph{Backbones, training, and decoding.}
All four frozen-backbone CRF heads are trained from scratch (rank-16 ReLU) on
FineWeb \citep{fineweb2024} (hash-deduplicated from all evaluation splits) using
AdamW (learning rate $3\times10^{-3}$, zero weight decay, gradient clip norm 5)
with FP32 CRF messages, and we evaluate the final checkpoint
(Table~\ref{tab:training-config}). Absorbing models reveal each remaining masked
token at stage $j\in\{0,\dots,K-1\}$ with probability $1/(K-j)$. The main
frontiers evaluate $K\in\{4,8,12,16,32,64\}$ (plus $24$ for Native and $128$
for Duo Native); confidence intervals use 10,000 paired bootstrap resamples.

\begin{table}[!htbp]
\centering\small
\renewcommand{\arraystretch}{1.08}
\caption{\textbf{Frozen-backbone CRF head configurations.} Training settings for the four-backbone text frontiers.}
\label{tab:training-config}\par\smallskip
\begin{tabular}{lrrrrrr}
\toprule
Backbone & Rank & Block & Train length & Batch & Updates & Parameters \\
\midrule
iLLaDA-8B-Base & 16 & 32 & 128 & 32 & 24,576 & 135,234 \\
Dream-v0-Base-7B & 16 & 32 & 128 & 8 & 49,152 & 118,338 \\
SDLLM-MDLM-1.7B & 16 & 16 & 256 & 8 & 24,576 & 71,874 \\
SDLLM-Duo-1.7B & 16 & 16 & 256 & 8 & 24,576 & 71,874 \\
\bottomrule
\end{tabular}
\end{table}

\paragraph{Shared-head math, code, and text.}
In Figure~\ref{fig:shared-frontiers}, we train a rank-64 CRF head with LoRA
adapters (averaged over three JoDD seeds and two finetuned Native seeds).
Finetuned Native trains LoRA adapters with token-wise cross-entropy, while
rank-4 tensor train and conditional-HMM CoDD share the adapted backbone and
Native's confidence reveal policy on GSM8K and MBPP. Math and code sweep risk
thresholds $r\in\{0.01,0.03,0.10,0.30\}$ with greedy token choices
(Table~\ref{tab:shared-tokens-per-call}); text uses 256 prefixes, 128 tokens,
and $T=1.0$ at batch size 1.

\begin{table}[!htbp]
\centering
\caption{\textbf{Tokens committed per backbone call in Figure~\ref{fig:shared-frontiers}.}
Total newly unmasked tokens divided by total backbone calls across examples.}
\label{tab:shared-tokens-per-call}\par\smallskip
\small
\begin{tabular}{@{}llrrrr@{}}
\toprule
Dataset & Method & \multicolumn{4}{c}{Risk threshold $r$} \\
\cmidrule(l){3-6}
 & & $0.01$ & $0.03$ & $0.10$ & $0.30$ \\
\midrule
GSM8K & Finetuned Native & 2.56 & 3.00 & 3.86 & 5.75 \\
 & Tensor train & 2.34 & 2.73 & 3.43 & 4.96 \\
 & CoDD & 2.41 & 2.78 & 3.52 & 4.91 \\
 & Joint discrete diffusion & 3.79 & 4.62 & 6.30 & 8.82 \\
\midrule
MBPP & Finetuned Native & 2.23 & 2.57 & 3.28 & 5.06 \\
 & Tensor train & 1.99 & 2.27 & 2.91 & 4.21 \\
 & CoDD & 2.09 & 2.33 & 2.91 & 4.76 \\
 & Joint discrete diffusion & 3.28 & 4.14 & 5.35 & 7.94 \\
\bottomrule
\end{tabular}
\end{table}

\Needspace{5\baselineskip}
\paragraph{Human preference study.}
\label{app:human-preference}
Continuations for Figure~\ref{fig:human-preference} are drawn on 100
prompts ($T=0.85$, top-$p=0.95$, 32-token windows, 128 generated
tokens) using 32 calls for frozen-backbone JoDD, 38/64/128 calls for finetuned
Native, 25 for CoDD, and 27 for tensor train. Sixteen blinded reviewers
completed 320 pairwise comparisons (21--22 per pair) on the first 60 words;
intervals use 100,000 within-pair bootstrap resamples
(Table~\ref{tab:human-preference-counts}).

\begin{table}[!htbp]
\centering
\caption{\textbf{Human preference summary.}
Scores average equally over opponents (ties worth half a win) across 320
blinded comparisons by 16 reviewers on the first 60 words; time is per
128-token continuation.}
\label{tab:human-preference-counts}\par\smallskip
\small
\setlength{\tabcolsep}{0pt}
\renewcommand{\arraystretch}{1.12}
\input{data/human_preference_counts_table}
\end{table}

\subsection{Additional baselines on SDLLM-MDLM}
\label{app:tt-comparison}

\paragraph{Tensor-train comparison.}
We train the released rank-4 tensor-train head \citep{tensortrain2026} on
frozen SDLLM-MDLM and FineWeb for 49,152 Adam updates (batch size 8, learning
rate $10^{-5}$, auxiliary loss weight 1) against a CRF head with matched
training exposure, with the final 24,576 updates sharing the same reveal-all
documents and masks. TT has 85.3M parameters and takes 4.82 hours on eight
MI250X GCDs; our CRF head has 71.9k parameters and takes 1.62 hours on one GCD
for its 24,576-update
reveal-all stage. JoDD achieves lower NLL and faster
generation at every budget from 4 to 64 calls
(Figure~\ref{fig:tensor-train}).

\begin{figure}[!htbp]
\centering
\includegraphics[width=\linewidth,trim=7bp 0 4bp 0,clip]{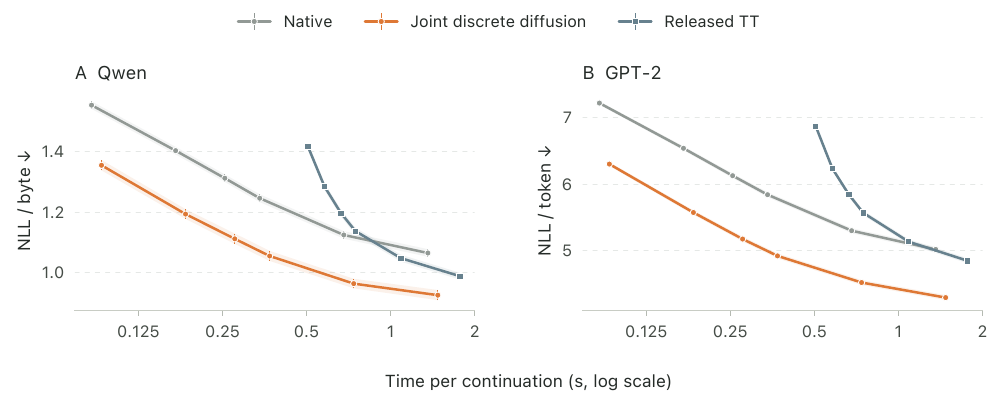}
\caption{\textbf{Matched-decoder comparison with tensor-train inference on SDLLM-MDLM.}
Native, JoDD, and released TT on the same 1,024 prefixes
with Bernoulli reveals across 4--64 calls (pointwise 95\% intervals).}
\label{fig:tensor-train}
\end{figure}

\paragraph{Factorized adapter.}
\label{app:factorized-adapter}
For Table~\ref{tab:factorized-adapter}B, we train a fresh CRF (71,874
parameters), a factorized adapter (71,810 parameters, $d=2176$, $\rho=16$), and
a fresh rank-4 TT head for 24,576 updates on the same data over frozen SDLLM-MDLM. The adapter shifts the token probabilities $u_i$ without coupling tokens:
\begin{equation}
\tilde u_i(c;z)\ \propto\ u_i(c;z)
\exp\Bigl\{\tfrac{\eta_i}{\sqrt{\rho}}(h_iW_h)(\bar e_cW_e)^{\top}\Bigr\},
\end{equation}
with $\eta_i$ from Equation~\eqref{eq:gate}. The adapter starts at Native
($W_h=0$) and the CRF at weak coupling ($s=-3$); checkpoints are selected
by minimum exact validation NLL and are evaluated together at 8, 16, and 32
calls on the 1,024-document set.

\Needspace{8\baselineskip}
\subsection{Objective, likelihood, and dependence}
\label{app:general-density}
\label{app:locality}

\paragraph{Objective comparison and joint sampling.}
For Figure~\ref{fig:objective}A, we take two ELBO-trained iLLaDA heads (12,288
updates each) and continue each for 12,288 updates under four-step ELBO or
reveal-all training on identical examples, corruptions, and reveal subsets
with fresh optimizers, selecting by validation NELBO. Reveal-all training
reduces four-step Qwen NLL by 0.11--0.14 nats/byte for both heads.
Figure~\ref{fig:objective}B shows the gain of joint over independent-marginal
sampling across all four backbones.

\paragraph{Subset likelihood across reveal rates.}
Figure~\ref{fig:objective}C evaluates the main iLLaDA head on 256 held-out
documents (2,048 states balanced over masked counts $k=1,\dots,128$) at
$r\in\{1/8,1/4,1/2,1\}$, dividing subset NLL by $rk$. Native has slightly
lower NLL at $r=1/8$ ($-0.025$ nats/token, 95\% CI $[-0.030,-0.020]$), whereas
the joint improves substantially as $r$ increases, reaching $+0.228$
nats/token ($[0.222,0.235]$) at $r=1$.

\begin{figure}[!htbp]
  \centering
  \includegraphics[width=\linewidth,trim=9bp 3bp 3bp 7bp,clip]{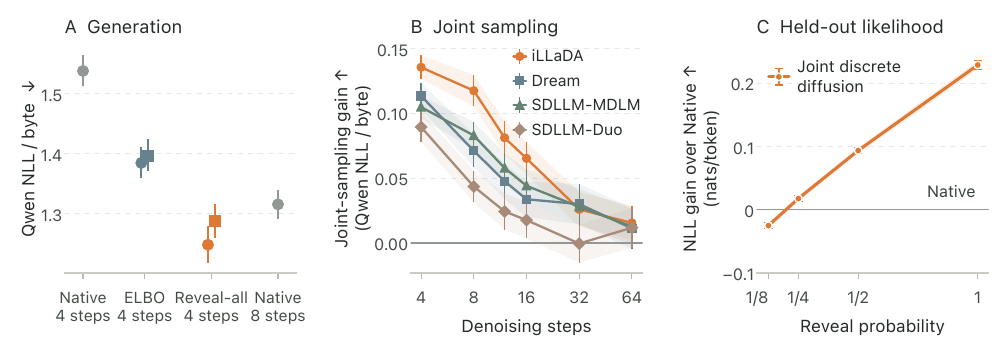}
  \caption{\textbf{Reveal-all training, coordinated sampling, and reveal-size dependence.}
  \textbf{A:} Four-step iLLaDA NLL after 12,288 ELBO or reveal-all
  updates from two matched ELBO heads (256 prompts, 128 tokens).
  \textbf{B:} Qwen NLL gain of joint over independent-marginal sampling across
  four backbones (1,024 documents).
  \textbf{C:} Normalized subset-NLL gain of the joint iLLaDA head over Native
  across reveal probabilities $r$ (256 documents). Positive favors the joint
  in B--C (95\% bootstrap intervals).}
  \label{fig:objective}
\end{figure}

\Needspace{4\baselineskip}
\paragraph{Step-free reuse and validation ELBO.}
Our main head learns one log strength $s$ (Equation~\eqref{eq:gate}). We
compare it against a \emph{mixed-step} ablation with 60 stage-specific
strengths $s_{K,j}$ ($K\in\{4,8,16,32\}$, $j\in\{0,\dots,K-1\}$), trained for
24,576 updates from the same four-step checkpoint. One step-free strength
matches the stage-specific head across 4--32 steps and extends naturally to
untrained intermediate budgets such as 12 steps
(Figure~\ref{fig:mechanism-language}A). Meanwhile, reveal-all training
improves four-step validation NELBO over continued ELBO training for both
starting heads (Figure~\ref{fig:mechanism-language}B).

\begin{figure}[!htbp]
  \centering
  \includegraphics[width=\linewidth,trim=14bp 4bp 6bp 4bp,clip]{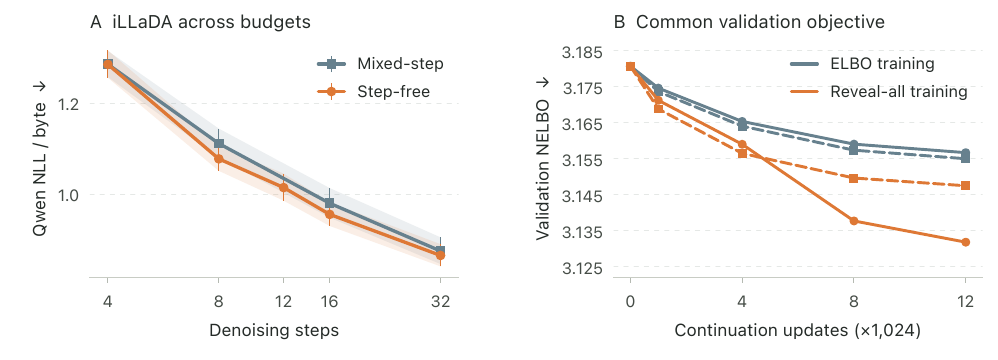}
  \caption{\textbf{Budget reuse and validation-ELBO trajectories on iLLaDA.}
  \textbf{A:} Step-free (one strength) versus mixed-step (60 strengths) over
  4--32 steps.
  \textbf{B:} Four-step validation NELBO during paired ELBO vs.\
  reveal-all continuation (two heads; 95\% intervals).}
  \label{fig:mechanism-language}
\end{figure}
\FloatBarrier

\paragraph{Held-out ELBO decomposition.}
Figure~\ref{fig:likelihood}A evaluates two ELBO-trained iLLaDA heads on 1,024
held-out documents across 4--32 steps (Bonferroni 95\% intervals over 24
comparisons). The joint lowers finite-grid NELBO over Native at 4, 8, and 16
steps (net gains $0.016$, $0.006$, and $0.002$ nats/token), while its own
independent marginals score slightly worse than Native; the held-out ELBO
improvement comes entirely from token dependence.

\begin{figure}[!htbp]
\centering
\includegraphics[width=\linewidth,trim=4bp 0 2bp 0,clip]{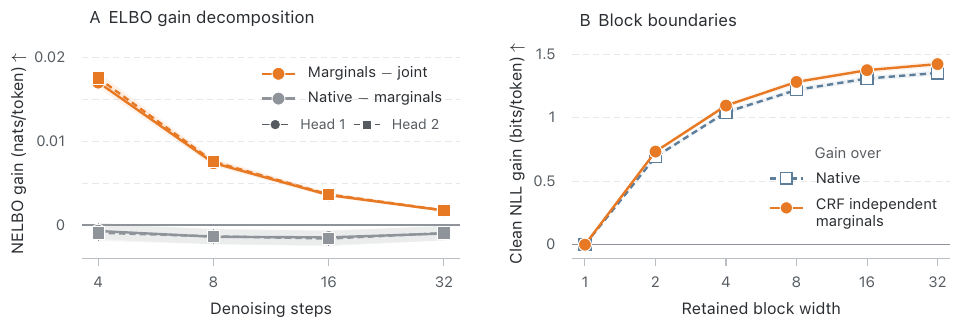}
\caption{\textbf{Held-out ELBO decomposition and chain-boundary ablation on iLLaDA.}
\textbf{A:} Finite-grid NELBO gain over Native split into marginal and
dependence terms for two ELBO-trained heads (1,024 documents; Bonferroni-adjusted
95\% intervals).
\textbf{B:} Clean NLL gain when cutting a fixed 32-token
reveal-all head into shorter blocks without retraining (256 documents;
pointwise 95\% intervals).}
\label{fig:likelihood}
\end{figure}

\paragraph{Range of token dependence.}
Figure~\ref{fig:locality} evaluates the main iLLaDA head on 256 held-out
documents (32-token prefixes, 128 masked tokens) across token pairs within the
same 32-token block (intervening tokens masked, averaging both reveal
directions). With pair marginal $p_{ij}$, singletons $p_i,p_j$, and
$\Lambda_{ij}=p_{ij}/(p_ip_j)$, we estimate full-vocabulary mutual information
via Monte Carlo (65,536 draws per pair; 262,144 at distance 1):
\begin{equation}
I(X_i;X_j\mid z)
=\frac{1}{\log 2}\E_{p_ip_j}\bigl[\Lambda_{ij}\log\Lambda_{ij}-\Lambda_{ij}+1\bigr].
\end{equation}
Adjacent tokens carry 91.1\% of the measured mutual information, and cutting
the fixed 32-token head into 8-token blocks retains 90.1\% of its clean NLL
gain over Native (Figure~\ref{fig:likelihood}B). Continuing training without
block boundaries (128-token chains) lowers full-mask clean NLL from
5.607 to 5.586 nats/token at $+1.9\%$ generation time, with 9 of 10 paired
generation-score intervals across 4--64 steps including zero, while mutual
information still drops to $2.6\times10^{-8}$ bits at distance 8; the short
range is intrinsic rather than a boundary artifact.

\subsection{Entropy controls}
\label{app:temperature}
\label{app:entropy-matched}

In Figure~\ref{fig:entropy-matched} (1,024-document evaluation set of
Table~\ref{tab:factorized-adapter}B on SDLLM-MDLM, plus a CoDD head trained on
the same examples and update budget), we sweep backbone-logit temperature and
tune each baseline to match JoDD ($T=1$) within $0.005$ nats of pooled GPT-2
unigram entropy (max gap $0.0046$ nats across all 15 comparisons). JoDD retains
lower NLL than every baseline at 8, 16, and 32 steps under both Qwen2.5-7B and
GPT-2-large, with all 30 paired 95\% intervals excluding zero.

We confirm the same behavior on iLLaDA 8B (256 held-out prompts, 128-token
continuations, 32 steps), scaling backbone log probabilities before CRF
inference while holding pair factors fixed ($T\in\{0.92,0.95,0.98,1.00\}$ for
Native; also $1.02,1.05$ for the CRF). At $T=1.05$, JoDD has higher unigram
entropy than Native at $T=1$ ($7.343$ vs.\ $7.268$ nats), lower Qwen NLL
($0.991$ vs.\ $1.035$), lower GPT-2 NLL ($4.718$ vs.\ $4.944$), and similar
duplicate 4-gram rate ($0.416\%$ vs.\ $0.334\%$;
Figure~\ref{fig:temperature-control}).

\begin{figure}[!htbp]
\centering
\includegraphics[width=\linewidth,trim=15bp 4bp 7bp 5bp,clip]{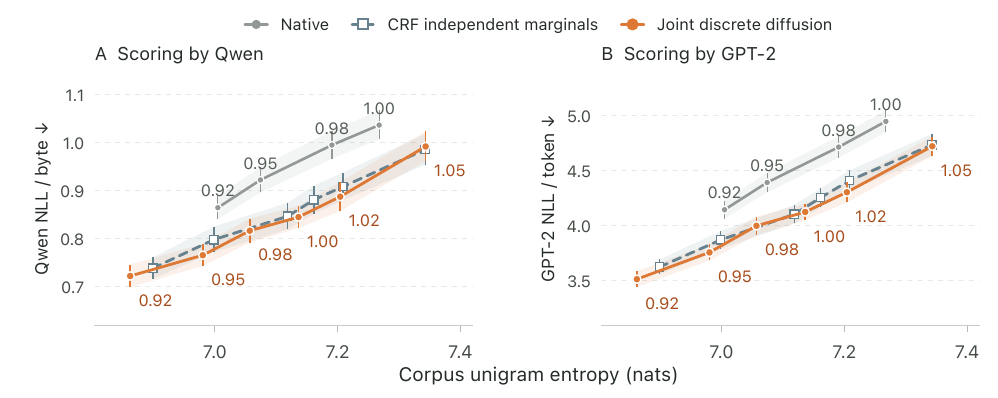}
\caption{\textbf{Temperature control on iLLaDA 8B.}
NLL versus corpus unigram entropy across backbone-logit temperatures (32 steps,
256 prompts, 128-token continuations; 95\% bootstrap intervals). Both CRF
curves use the labeled orange temperatures.}
\label{fig:temperature-control}
\end{figure}

\clearpage
\subsection{Generation scored by GPT-2}
\label{app:frontiers-gpt2}

Figure~\ref{fig:frontiers-gpt2} scores the same generations and runtimes as
Figure~\ref{fig:frontiers} under GPT-2-large.

\begin{figure}[!htbp]
\centering
\includegraphics[width=\linewidth]{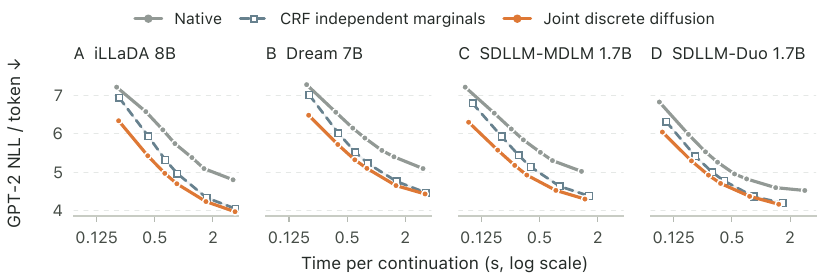}
\caption{\textbf{Quality--runtime frontiers under GPT-2-large.}
Same generations and runtimes as Figure~\ref{fig:frontiers} (1,024 documents;
95\% bootstrap intervals).}
\label{fig:frontiers-gpt2}
\end{figure}

\subsection{Example generations}
\label{app:example-generations}

Table~\ref{tab:example-generations} shows shared-prompt continuations from
iLLaDA 8B.

\input{data/example_generations.tex}
\endgroup

%% file: data/human_preference_counts_table.tex
\begin{tabular*}{\linewidth}{@{\extracolsep{\fill}}lcc@{\hspace{12pt}\extracolsep{\fill}}cccc@{}}
\toprule
Model & Calls & Time (s) & Preference (\%) & Wins & Ties & Losses \\
\midrule
Finetuned Native & 128 & 5.03 & 91.5 & 94 & 8 & 5 \\
\textbf{Joint discrete diffusion} & \textbf{32} & \textbf{1.56} & \textbf{67.3} & \textbf{61} & \textbf{21} & \textbf{24} \\
Finetuned Native & 64 & 2.64 & 56.7 & 50 & 19 & 36 \\
Finetuned Native & 38 & 1.58 & 29.0 & 13 & 36 & 58 \\
Tensor train & 27 & 1.57 & 28.9 & 16 & 31 & 62 \\
CoDD & 25 & 1.57 & 26.7 & 14 & 29 & 63 \\
\bottomrule
\end{tabular*}

%% file: data/example_generations.tex
\begin{table}[!htbp]
\centering
\caption{\textbf{Example generations with iLLaDA 8B at temperature 1.0.} We show the shared 32-token prompt and the first 80 words of each 256-token continuation.}
\label{tab:example-generations}\par\smallskip
\small
\setlength{\tabcolsep}{5pt}
\renewcommand{\arraystretch}{1.12}
\begin{tabular}{@{}>{\raggedright\arraybackslash}p{.21\linewidth}>{\centering\arraybackslash}p{.065\linewidth}>{\raggedright\arraybackslash}p{\dimexpr .725\linewidth-4\tabcolsep\relax}@{}}
\toprule
\multicolumn{3}{@{}p{\linewidth}@{}}{\textbf{Prompt.} A lot of school subjects teach students to seek out ``The Right Answer.'' But when we engage in a creative project, ``The Right Answer'' doesn't} \\
\midrule
\textbf{Method} & \textbf{Steps} & \textbf{Continuation} \\
\midrule
Native & 64 & always exist. Thus we give students a E, E \& Execution. , Every practice in coaching is an imaginative alchemy, Discipline is not learning is a ``EvaL Itsp'', yet at the same time it can also be. It can become `evil' when we deny creative freedom and force iron-fast ideations upon ourselves and others. It crystalises thought, can't be said to be good to creativity. But we service the curiosity of students, we show people what interests open their minds \ldots \\
\addlinespace[5pt]
CRF independent marginals & 32 & exist. To understand the focus, no clearly need a few parts: Every practice you engage in affects and will eventually affect others. `` I sent a word, who set itself free'' Last week we spoke about how we naturally respond to fighting against ``evil,'' but we also naturally respond to retracting our energy back into ourselves. People want calmness, stability, a firmness. When they respond to our waywardness we will likely recede. Perhaps we can invite out money of their \ldots \\
\addlinespace[5pt]
Joint discrete diffusion & 32 & exist. A good project will challenge and stimulate our students, prompting them to stretch towards a deeper understanding. In an artistic project, there won't be ``The Right Solution.'' When you mix the subjects of learning, the result will be even more absorbing and engaging. We know that teaching a subject by using art or design is a powerful match. But that mix needs to be carefully balanced and that creativity and technical skills, starting with writing, needs to be infused. \ldots \\
\bottomrule
\end{tabular}
\end{table}

%% file: main.bbl
\begin{thebibliography}{27}
\providecommand{\natexlab}[1]{#1}
\providecommand{\url}[1]{\texttt{#1}}
\expandafter\ifx\csname urlstyle\endcsname\relax
  \providecommand{\doi}[1]{doi: #1}\else
  \providecommand{\doi}{doi: \begingroup \urlstyle{rm}\Url}\fi

\bibitem[Austin et~al.(2021{\natexlab{a}})Austin, Johnson, Ho, Tarlow, and
  van~den Berg]{austin2021structured}
Jacob Austin, Daniel~D. Johnson, Jonathan Ho, Daniel Tarlow, and Rianne van~den
  Berg.
\newblock Structured denoising diffusion models in discrete state-spaces.
\newblock \emph{Advances in Neural Information Processing Systems},
  34:\penalty0 17981--17993, 2021{\natexlab{a}}.

\bibitem[Austin et~al.(2021{\natexlab{b}})Austin, Odena, Nye, Bosma,
  Michalewski, Dohan, Jiang, Cai, Terry, Le, and Sutton]{austin2021mbpp}
Jacob Austin, Augustus Odena, Maxwell Nye, Maarten Bosma, Henryk Michalewski,
  David Dohan, Ellen Jiang, Carrie Cai, Michael Terry, Quoc Le, and Charles
  Sutton.
\newblock Program synthesis with large language models.
\newblock \emph{arXiv preprint arXiv:2108.07732}, 2021{\natexlab{b}}.
\newblock URL \url{https://arxiv.org/abs/2108.07732}.

\bibitem[Chiu et~al.(2021)Chiu, Deng, and Rush]{chiu2021low}
Justin Chiu, Yuntian Deng, and Alexander Rush.
\newblock Low-rank constraints for fast inference in structured models.
\newblock \emph{Advances in Neural Information Processing Systems},
  34:\penalty0 2887--2898, 2021.

\bibitem[Chow \& Liu(1968)Chow and Liu]{chow1968}
C.~K. Chow and C.~N. Liu.
\newblock Approximating discrete probability distributions with dependence
  trees.
\newblock \emph{IEEE Transactions on Information Theory}, 14\penalty0
  (3):\penalty0 462--467, 1968.
\newblock \doi{10.1109/TIT.1968.1054142}.

\bibitem[Cobbe et~al.(2021)Cobbe, Kosaraju, Bavarian, Chen, Jun, Kaiser,
  Plappert, Tworek, Hilton, Nakano, Hesse, and Schulman]{cobbe2021gsm8k}
Karl Cobbe, Vineet Kosaraju, Mohammad Bavarian, Mark Chen, Heewoo Jun, Lukasz
  Kaiser, Matthias Plappert, Jerry Tworek, Jacob Hilton, Reiichiro Nakano,
  Christopher Hesse, and John Schulman.
\newblock Training verifiers to solve math word problems.
\newblock \emph{arXiv preprint arXiv:2110.14168}, 2021.
\newblock URL \url{https://arxiv.org/abs/2110.14168}.

\bibitem[Floquet et~al.(2026)Floquet, Le~Roux, and
  Tomeh]{floquet2026approximate}
Nicolas Floquet, Joseph Le~Roux, and Nadi Tomeh.
\newblock Diffusion-{MF}: Approximate structured diffusion for sequence
  labelling.
\newblock \emph{arXiv preprint arXiv:2606.18856}, 2026.
\newblock URL \url{https://arxiv.org/abs/2606.18856}.

\bibitem[Hoogeboom et~al.(2021)Hoogeboom, Nielsen, Jaini, Forr{\'e}, and
  Welling]{hoogeboom2021argmax}
Emiel Hoogeboom, Didrik Nielsen, Priyank Jaini, Patrick Forr{\'e}, and Max
  Welling.
\newblock Argmax flows and multinomial diffusion: Learning categorical
  distributions.
\newblock \emph{Advances in Neural Information Processing Systems},
  34:\penalty0 12454--12465, 2021.

\bibitem[Hu et~al.(2022)Hu, Shen, Wallis, Allen-Zhu, Li, Wang, Wang, and
  Chen]{hu2021lora}
Edward~J. Hu, Yelong Shen, Phillip Wallis, Zeyuan Allen-Zhu, Yuanzhi Li, Shean
  Wang, Lu~Wang, and Weizhu Chen.
\newblock {LoRA}: Low-rank adaptation of large language models.
\newblock In \emph{International Conference on Learning Representations}, 2022.
\newblock URL \url{https://openreview.net/forum?id=nZeVKeeFYf9}.

\bibitem[Kim \& Sung(2026)Kim and Sung]{tensortrain2026}
Byoungkwon Kim and Minhyuk Sung.
\newblock Tensor-train joint modeling for few-step discrete diffusion.
\newblock \emph{arXiv preprint arXiv:2607.03788}, 2026.
\newblock URL \url{https://arxiv.org/abs/2607.03788}.

\bibitem[Lafferty et~al.(2001)Lafferty, McCallum, and Pereira]{crf2001}
John Lafferty, Andrew McCallum, and Fernando Pereira.
\newblock Conditional random fields: Probabilistic models for segmenting and
  labeling sequence data.
\newblock In \emph{Proceedings of the Eighteenth International Conference on
  Machine Learning}, pp.\  282--289. Morgan Kaufmann, 2001.
\newblock URL \url{https://www.cs.columbia.edu/~jebara/6772/papers/crf.pdf}.

\bibitem[Li et~al.(2026)Li, Shao, Wang, Yu, Van~den Broeck, and Liu]{codd2026}
Ian Li, Zilei Shao, Benjie Wang, Rose Yu, Guy Van~den Broeck, and Anji Liu.
\newblock Breaking the factorization barrier in diffusion language models.
\newblock In \emph{Proceedings of the 43rd International Conference on Machine
  Learning}, volume 306 of \emph{Proceedings of Machine Learning Research},
  pp.\  69716--69732. PMLR, 2026.
\newblock URL \url{https://proceedings.mlr.press/v306/li26fd.html}.

\bibitem[Liu et~al.(2025)Liu, Broadrick, Niepert, and Van~den
  Broeck]{copula2025}
Anji Liu, Oliver Broadrick, Mathias Niepert, and Guy Van~den Broeck.
\newblock Discrete copula diffusion.
\newblock In \emph{International Conference on Learning Representations}, 2025.
\newblock URL \url{https://openreview.net/forum?id=FXw0okNcOb}.

\bibitem[Louis(1982)]{louis1982}
Thomas~A. Louis.
\newblock Finding the observed information matrix when using the {EM}
  algorithm.
\newblock \emph{Journal of the Royal Statistical Society: Series B
  (Methodological)}, 44\penalty0 (2):\penalty0 226--233, 1982.
\newblock \doi{10.1111/j.2517-6161.1982.tb01203.x}.

\bibitem[Nie et~al.(2026)Nie, Min, Xu, Huang, Song, Shan, Lin, Zhao, Li, and
  Wen]{illada2026}
Shen Nie, Qiyang Min, Shaoxuan Xu, Zihao Huang, Yuxuan Song, Yong Shan, Yankai
  Lin, Wayne~Xin Zhao, Chongxuan Li, and Ji-Rong Wen.
\newblock Improved large language diffusion models.
\newblock \emph{arXiv preprint arXiv:2606.25331}, 2026.
\newblock URL \url{https://arxiv.org/abs/2606.25331}.

\bibitem[{NVIDIA}(2026{\natexlab{a}})]{sdllmduo2026}
{NVIDIA}.
\newblock {SDLLM-Duo-1.7B-Base}.
\newblock Model release, 2026{\natexlab{a}}.
\newblock URL \url{https://huggingface.co/nvidia/SDLLM-Duo-1.7B-Base}.

\bibitem[{NVIDIA}(2026{\natexlab{b}})]{sdllmmdlm2026}
{NVIDIA}.
\newblock {SDLLM-MDLM-1.7B-Base}.
\newblock Model release, 2026{\natexlab{b}}.
\newblock URL \url{https://huggingface.co/nvidia/SDLLM-MDLM-1.7B-Base}.

\bibitem[Ou et~al.(2025)Ou, Nie, Xue, Zhu, Sun, Li, and Li]{radd2025}
Jingyang Ou, Shen Nie, Kaiwen Xue, Fengqi Zhu, Jiacheng Sun, Zhenguo Li, and
  Chongxuan Li.
\newblock Your absorbing discrete diffusion secretly models the conditional
  distributions of clean data.
\newblock In \emph{International Conference on Learning Representations}, 2025.
\newblock URL
  \url{https://proceedings.iclr.cc/paper_files/paper/2025/hash/a365e37c18fb91af547a2f0012a89e98-Abstract-Conference.html}.

\bibitem[Penedo et~al.(2024)Penedo, Kydl{\'i}{\v c}ek, Ben~allal, Lozhkov,
  Mitchell, Raffel, Von~Werra, and Wolf]{fineweb2024}
Guilherme Penedo, Hynek Kydl{\'i}{\v c}ek, Loubna Ben~allal, Anton Lozhkov,
  Margaret Mitchell, Colin Raffel, Leandro Von~Werra, and Thomas Wolf.
\newblock The {FineWeb} datasets: Decanting the web for the finest text data at
  scale.
\newblock In \emph{Advances in Neural Information Processing Systems},
  volume~37, 2024.
\newblock URL
  \url{https://proceedings.neurips.cc/paper_files/paper/2024/hash/370df50ccfdf8bde18f8f9c2d9151bda-Abstract-Datasets_and_Benchmarks_Track.html}.

\bibitem[{Qwen} et~al.(2025){Qwen}, Yang, Yang, Zhang, Hui, Zheng, Yu,
  et~al.]{qwen2025}
{Qwen}, An~Yang, Baosong Yang, Beichen Zhang, Binyuan Hui, Bo~Zheng, Bowen Yu,
  et~al.
\newblock {Qwen2.5} technical report.
\newblock \emph{arXiv preprint arXiv:2412.15115}, 2025.
\newblock URL \url{https://arxiv.org/abs/2412.15115v2}.
\newblock Version 2, January 2025.

\bibitem[Radford et~al.(2019)Radford, Wu, Child, Luan, Amodei, and
  Sutskever]{gpt22019}
Alec Radford, Jeffrey Wu, Rewon Child, David Luan, Dario Amodei, and Ilya
  Sutskever.
\newblock Language models are unsupervised multitask learners.
\newblock Technical report, OpenAI, 2019.
\newblock URL
  \url{https://cdn.openai.com/better-language-models/language_models_are_unsupervised_multitask_learners.pdf}.

\bibitem[Sahoo et~al.(2024)Sahoo, Arriola, Schiff, Gokaslan, Marroquin, Chiu,
  Rush, and Kuleshov]{mdlm2024}
Subham~Sekhar Sahoo, Marianne Arriola, Yair Schiff, Aaron Gokaslan, Edgar
  Marroquin, Justin~T. Chiu, Alexander Rush, and Volodymyr Kuleshov.
\newblock Simple and effective masked diffusion language models.
\newblock In \emph{Advances in Neural Information Processing Systems},
  volume~37, 2024.
\newblock URL
  \url{https://papers.nips.cc/paper_files/paper/2024/hash/eb0b13cc515724ab8015bc978fdde0ad-Abstract-Conference.html}.

\bibitem[Sahoo et~al.(2025)Sahoo, Deschenaux, Gokaslan, Wang, Chiu, and
  Kuleshov]{duo2025}
Subham~Sekhar Sahoo, Justin Deschenaux, Aaron Gokaslan, Guanghan Wang,
  Justin~T. Chiu, and Volodymyr Kuleshov.
\newblock The diffusion duality.
\newblock In \emph{Proceedings of the 42nd International Conference on Machine
  Learning}, volume 267 of \emph{Proceedings of Machine Learning Research},
  pp.\  52584--52619. PMLR, 2025.
\newblock URL \url{https://proceedings.mlr.press/v267/sahoo25a.html}.

\bibitem[Sahoo et~al.(2026)Sahoo, Lemercier, Yang, Deschenaux, Liu, Thickstun,
  and Juki{\'c}]{sdllm2026}
Subham~Sekhar Sahoo, Jean-Marie Lemercier, Zhihan Yang, Justin Deschenaux,
  Jingyu Liu, John Thickstun, and Ante Juki{\'c}.
\newblock Scaling beyond masked diffusion language models.
\newblock In \emph{Proceedings of the 43rd International Conference on Machine
  Learning}, volume 306 of \emph{Proceedings of Machine Learning Research},
  pp.\  106997--107014. PMLR, 2026.
\newblock URL \url{https://proceedings.mlr.press/v306/sahoo26a.html}.

\bibitem[Shi et~al.(2024)Shi, Han, Wang, Doucet, and
  Titsias]{shi2024simplified}
Jiaxin Shi, Kehang Han, Zhe Wang, Arnaud Doucet, and Michalis Titsias.
\newblock Simplified and generalized masked diffusion for discrete data.
\newblock \emph{Advances in Neural Information Processing Systems},
  37:\penalty0 103131--103167, 2024.

\bibitem[Sun et~al.(2019)Sun, Li, Wang, He, Lin, and Deng]{sun2019fast}
Zhiqing Sun, Zhuohan Li, Haoqing Wang, Di~He, Zi~Lin, and Zhihong Deng.
\newblock Fast structured decoding for sequence models.
\newblock \emph{Advances in Neural Information Processing Systems}, 32, 2019.

\bibitem[Yang et~al.(2022)Yang, Liu, and Tu]{yang2022dynamic}
Songlin Yang, Wei Liu, and Kewei Tu.
\newblock Dynamic programming in rank space: Scaling structured inference with
  low-rank {HMMs} and {PCFGs}.
\newblock In \emph{Proceedings of the 2022 Conference of the North American
  Chapter of the Association for Computational Linguistics: Human Language
  Technologies}, pp.\  4797--4809, 2022.

\bibitem[Ye et~al.(2025)Ye, Xie, Zheng, Gao, Wu, Jiang, Li, and
  Kong]{dream2025}
Jiacheng Ye, Zhihui Xie, Lin Zheng, Jiahui Gao, Zirui Wu, Xin Jiang, Zhenguo
  Li, and Lingpeng Kong.
\newblock Dream {7B}: Diffusion large language models.
\newblock \emph{arXiv preprint arXiv:2508.15487}, 2025.
\newblock URL \url{https://arxiv.org/abs/2508.15487}.

\end{thebibliography}
